\documentclass[10pt,twocolumn,letterpaper]{article}
\usepackage[pagenumbers]{cvpr}
\usepackage[T1]{fontenc}
\usepackage{amsmath,amssymb}
\usepackage{booktabs,array,multirow}
\usepackage{graphicx}
\usepackage{xspace}
\usepackage{tikz}
\usetikzlibrary{arrows.meta,positioning,calc}

\usepackage{colortbl}
\definecolor{jointrow}{RGB}{235,243,252}
\definecolor{tablepanel}{RGB}{239,241,244}
\definecolor{tablegroupbg}{RGB}{247,248,250}
\definecolor{tableink}{RGB}{44,54,69}
\newcommand{\paperTableStyle}{\fontsize{9.5}{11.4}\selectfont\renewcommand{\arraystretch}{1.1}\setlength{\tabcolsep}{3pt}}
\newcommand{\benchhead}[1]{{\fontsize{9}{10.8}\selectfont\shortstack{#1}}}

\newcommand{\traininggroup}[1]{\fontsize{9}{10.8}\selectfont\color{tableink}\textit{#1}}

\newlength{\tablegroupwidth}
\newsavebox{\tablecellmeasurebox}
\newcommand{\measureGroupCell}[1]{%
  \sbox{\tablecellmeasurebox}{#1}%
  \ifdim\wd\tablecellmeasurebox>\tablegroupwidth
    \setlength{\tablegroupwidth}{\wd\tablecellmeasurebox}%
  \fi%
}
\newcommand{\groupcell}[1]{\makebox[\tablegroupwidth][c]{#1}}
\newcommand{\measureGroupPair}[1]{%
  \sbox{\tablecellmeasurebox}{#1}%
  \ifdim\dimexpr(\wd\tablecellmeasurebox-2\tabcolsep)/2\relax>\tablegroupwidth
    \setlength{\tablegroupwidth}{\dimexpr(\wd\tablecellmeasurebox-2\tabcolsep)/2\relax}%
  \fi%
}

\newsavebox{\jointtablebox}
\newcommand{\fitwidth}[3]{\sbox{\jointtablebox}{#3}\ifdim\wd\jointtablebox>#1\relax\resizebox{#1}{#2}{\usebox{\jointtablebox}}\else\usebox{\jointtablebox}\fi}
\newcommand{\scaleTableToWidth}[2]{%
  \sbox{\jointtablebox}{#2}%
  \pgfmathsetmacro{\jointtablescale}{min(1,(\the\dimexpr#1\relax)/(\the\wd\jointtablebox))}%
  \typeout{Table scale: \jointtablescale; natural width: \the\wd\jointtablebox}%
  \scalebox{\jointtablescale}{\usebox{\jointtablebox}}%
}

\makeatletter
\newcommand{\jointrowbandheight}{\dimexpr\ht\@arstrutbox+\dp\@arstrutbox\relax}
\newcommand{\jointrowband}{%
  \noalign{%
    \begingroup
    \color{jointrow}%
    \hrule height\jointrowbandheight
    \kern-\jointrowbandheight
    \endgroup
  }%
}
\makeatother

\definecolor{cvprblue}{rgb}{0.21,0.49,0.74}
\usepackage[pagebackref,breaklinks,colorlinks,allcolors=cvprblue]{hyperref}
\hypersetup{pdftitle={Unifying Expert Distillation for Multimodal Understanding and Generation}}
\usepackage[capitalize,nameinlink]{cleveref}
\AtEndPreamble{%
  \crefname{figure}{Fig.}{Figs.}
  \Crefname{figure}{Fig.}{Figs.}
  \crefname{table}{Table}{Tables}
  \Crefname{table}{Table}{Tables}
  \crefname{equation}{Eq.}{Eqs.}
  \Crefname{equation}{Eq.}{Eqs.}
  \crefname{section}{Sec.}{Secs.}
  \Crefname{section}{Sec.}{Secs.}
  \crefname{subsection}{Sec.}{Secs.}
  \Crefname{subsection}{Sec.}{Secs.}
  \crefname{subsubsection}{Sec.}{Secs.}
  \Crefname{subsubsection}{Sec.}{Secs.}
  \crefname{appendix}{Appendix}{Appendices}
  \Crefname{appendix}{Appendix}{Appendices}
  \crefname{subappendix}{Appendix}{Appendices}
  \Crefname{subappendix}{Appendix}{Appendices}
  \crefname{subsubappendix}{Appendix}{Appendices}
  \Crefname{subsubappendix}{Appendix}{Appendices}
}

\def\confName{CVPR}
\def\confYear{2027}
\title{Unifying Expert Distillation for Multimodal Understanding and Generation}
\author{
Quanfeng Lu$^{1}$\thanks{Work done during an internship at Tencent Yuanbao.} \quad Yike Wang$^{1}$ \quad Yuheng Lei$^{1}$ \\ 
Haotian Liang$^{1}$ \quad Jiayan Guo$^{2}$ \quad Sijun He$^{2}$ \quad Ping Luo$^{1}$\\[0.5em]
$^{1}$The University of Hong Kong \qquad $^{2}$Yuanbao Team, Tencent\\[0.3em]
{\small\url{https://github.com/Lqf-HFNJU/IRIS-OPD}}
}

\begin{document}
\setcounter{footnote}{1} 
\maketitle
\begin{abstract}
Can a model that already understands, generates, and edits images improve all three capabilities together? We introduce \emph{IRIS-OPD}, a joint on-policy distillation method that consolidates task-specific teacher knowledge in one unified multimodal student. Each task is routed to its corresponding teacher, which predicts at states sampled by the current student. The student matches next-token distributions at autoregressive answer prefixes for understanding and flow velocities along diffusion trajectories for image generation and editing. These objectives jointly update the student without requiring dataset-provided reference answers or target images as training targets. The updated student supplies the states for the next iteration. Across 22 benchmarks, IRIS-OPD improves BAGEL on average in both general and reasoning evaluations across all three tasks. Controlled state-source comparisons show stronger performance than three off-policy controls on representative reasoning benchmarks across the three tasks. Compared with understanding-only and generation-and-editing distillation on their respective tasks, IRIS-OPD approaches their mean relative gains over BAGEL on general evaluations and exceeds them on reasoning evaluations in all three tasks.
\end{abstract}

\begin{figure}[t]
\centering
\includegraphics[width=\linewidth]{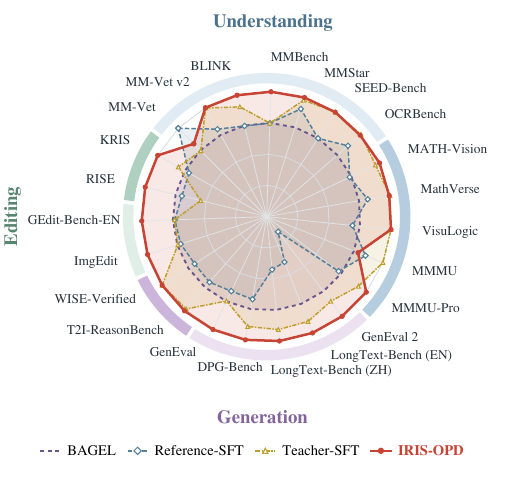}
\caption{Performance of IRIS-OPD compared with BAGEL and SFT baselines across understanding, generation, and editing. Radial scales are normalized per benchmark.}
\label{fig:frontpage_radar}
\end{figure}

\section{Introduction}
\label{sec:introduction}

Bringing several capabilities into one model does not guarantee that further training improves them together. Unified multimodal models (UMMs) already combine image understanding and generation~\cite{bagel,emu3,showo2,chameleon,vilau,janus}, and models such as BAGEL also support editing. These tasks draw on visual perception, instruction following, and knowledge-intensive reasoning, placing distinct demands on the same model. How can post-training build on this existing competence to improve understanding, generation, and editing together?

A standard way to improve these models is supervised fine-tuning (SFT) on annotated answers and target images. Effective SFT depends on both supervision quality and compatibility with the initial model. Controlled experiments show that instruction quality affects multimodal fine-tuning performance even at a fixed data budget~\cite{oasis}. Image-generation recipes likewise emphasize carefully constructed image-text pairs and informative captions~\cite{pixartalpha}. Beyond quality, selecting reference responses that better match the initial model's distribution can outperform using responses from a stronger teacher~\cite{grape}. Indeed, directly fine-tuning on stronger-teacher outputs can even degrade an already capable student's performance, with stylistic mismatch identified as an important contributing factor~\cite{tessy}. Applying SFT across understanding, generation, and editing therefore requires constructing suitable targets for each task while accounting for the starting model's capabilities and behavior. These requirements motivate alternative approaches with less reliance on extensive task-specific data curation.

Knowledge distillation offers an alternative that uses predictions from task-specific teachers as training targets. The key design choice is where to query those teachers.
Fixed text sequences may supply prefixes that differ from the student's own continuations; on-policy distillation addresses this mismatch by querying teachers on student-generated prefixes~\cite{gkd}. For images, diffusion studies identify differences between target-derived training inputs and the states visited during sampling~\cite{inputperturbation}, motivating teacher feedback along student trajectories for continuous generation~\cite{diffusionopd}. This suggests using teacher predictions at the current student's own states in place of separately prepared reference outputs. We investigate whether applying this principle jointly to autoregressive text and flow-based images can improve a unified student's capabilities together.

We introduce \emph{IRIS-OPD}, a joint on-policy distillation (OPD) method for one unified student. Its principle is to find teachers suited to the student's states, let the student generate, then ask the corresponding teacher how to continue. For understanding, the current student samples autoregressive answer prefixes and matches the understanding teacher's next-token distributions at those prefixes. For generation and editing, it samples states along continuous image trajectories and matches the assigned teacher's flow velocities at the same intermediate states. These two forms of feedback jointly update one student, which supplies the states for the next iteration. Given the task inputs, the objective relies on teacher predictions. This allows us to draw on the capabilities of existing external teachers to guide the student, without requiring dataset-provided reference answers or target images as training targets.

We use BAGEL~\cite{bagel} as the student and select Qwen2.5-VL-72B-Instruct~\cite{qwen25vl} as the understanding teacher, as they share the same Qwen2.5 language-model family and text vocabulary. For generation and editing, we select Z-Image~\cite{zimage} and FLUX.1 Kontext [dev]~\cite{kontext} as the respective teachers, both of which share BAGEL's FLUX VAE latent space. This joint approach yields broad improvements within a single model (\cref{fig:frontpage_radar}). Evaluation on 22 benchmarks shows positive mean relative gains over BAGEL in both general and reasoning capabilities across all three tasks. Controlled comparisons further show that on-policy distillation outperforms three off-policy controls on representative reasoning benchmarks across all three tasks. Compared with understanding-only or generation-and-editing distillation on the corresponding tasks, IRIS-OPD approaches their mean gains on general evaluations and exceeds them on reasoning evaluations in all three tasks (\cref{fig:joint_distillation_gap}). These results show that joint distillation can consolidate task-specific improvements while delivering further reasoning gains within the same model.

Our contributions are threefold. 1) We introduce IRIS-OPD, which unifies autoregressive text and flow-based image distillation by matching task-specific teacher predictions at states sampled by the current student. 2) We establish the value of on-policy state sampling through controlled comparisons with three off-policy state sources, demonstrating stronger performance on representative reasoning benchmarks across understanding, generation, and editing. 3) We show that joint distillation approaches the corresponding task-specific models' mean relative gains on general evaluations and exceeds them on reasoning evaluations across understanding, generation, and editing.
\begin{figure*}[t!]
\centering
\includegraphics[width=\textwidth]{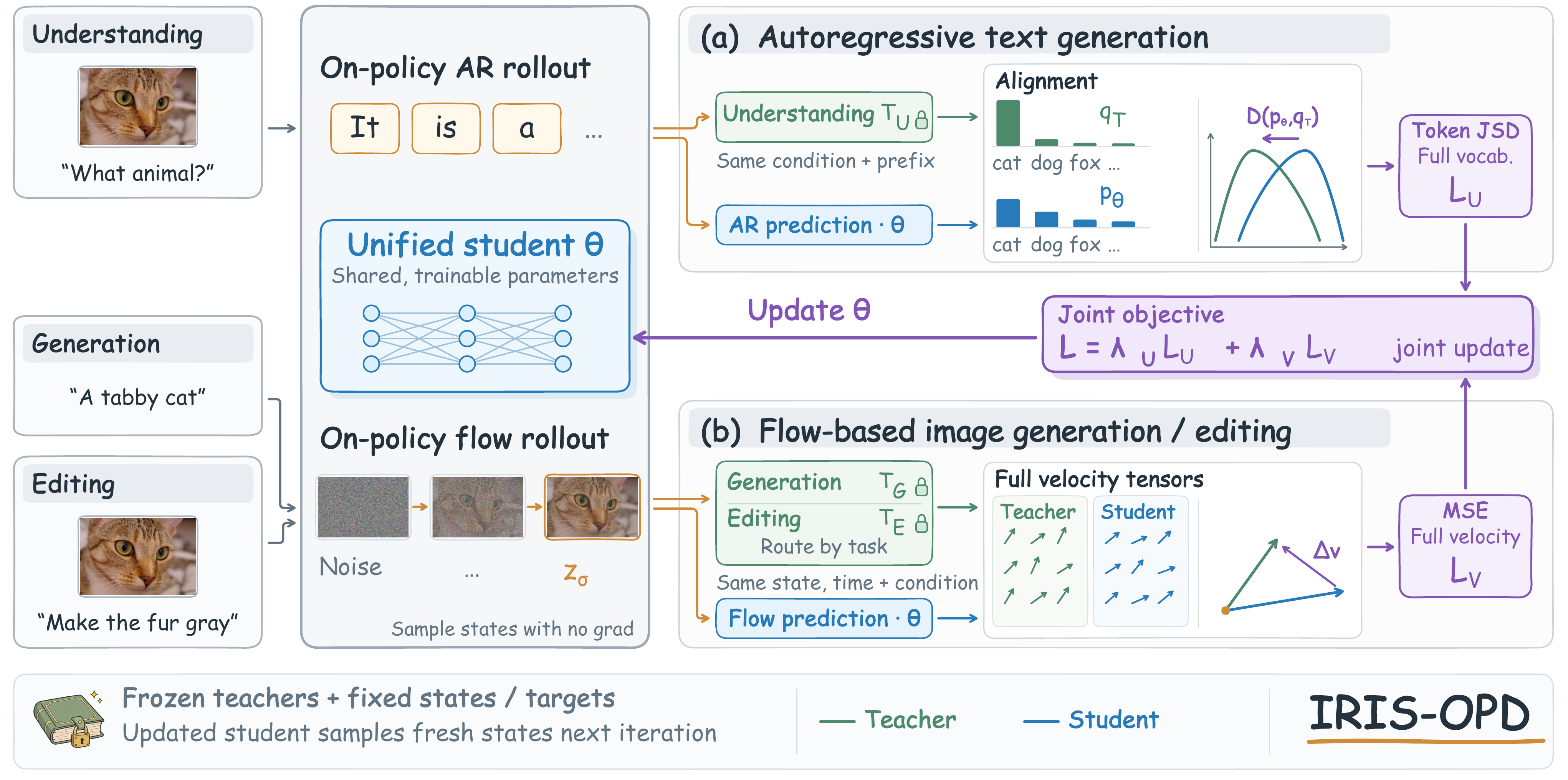}
\caption{Overview of IRIS-OPD. Each training example is routed to a frozen teacher according to its task. Autoregressive distillation matches teacher token distributions at student-generated prefixes for understanding, while diffusion distillation matches teacher velocity predictions at sampled student states for generation and editing. The two objectives are weighted and combined to update the unified student, with sampled states and teacher targets held fixed within each update.}
\label{fig:method}
\end{figure*}

\section{Related Work}
\label{sec:related_work}

\subsection{Unified Multimodal Models (UMMs)}

UMMs support visual understanding and generation within a single model. They can be organized by their text and image prediction processes. Autoregressive backbones sequentially predict text and discrete visual tokens~\cite{chameleon,vilau,emu3,janus,unifork,arm}. Diffusion models denoise both text and images~\cite{unidisc,mmada,muddit,lavidao,luminadimoo}. Hybrid models combine autoregressive text prediction with image diffusion or flow matching~\cite{showo,transfusion,bagel,showo2,tuna2,sensenova}. Such hybrids can be composite, connecting specialized understanding and generation models~\cite{metamorph,metaqueries,blip3o}, or native, integrating both capabilities within one backbone~\cite{mogao,bagel,showo2,tuna2,rxbrain}. We build on BAGEL~\cite{bagel} and preserve its native autoregressive text and continuous-flow visual processes during joint post-training.

\subsection{Post-Training of Unified Multimodal Models}

UMM post-training research spans four main directions. First, data-centric approaches construct high-quality editing examples and interleaved reasoning trajectories~\cite{zheng2026uniedit,gu2025thinkmorph}. Second, capability-specific approaches leverage representations, feedback, or outputs from one capability to enhance the other~\cite{xie2025reca,pan2026gvu,jin2025srum,huang2026alphagrpo}. Third, self-training and self-improvement methods construct supervision by filtering, revising, or reconstructing model-generated outputs~\cite{internalgap,unicorn,prism}. Finally, joint approaches couple understanding and generation~\cite{hermesflow,unirl,ctopd} or optimize text and image decisions in interleaved generation and reasoning~\cite{unifiedgrpo,braid}. Within this direction, we investigate joint distillation, focusing on the form of teacher feedback and its application to states visited by the current student.

\subsection{On-Policy Distillation (OPD)}

Generalized Knowledge Distillation (GKD) matches teacher distributions on student-generated prefixes~\cite{gkd}. DiffusionOPD and DanceOPD transfer visual expertise along student rollouts~\cite{diffusionopd,danceopd}, alongside work on targets, self-distillation, and image-to-video transfer~\cite{stepopd,dopds,mild}. In autoregressive video diffusion, Self Forcing uses student rollouts for distribution matching~\cite{self_forcing}. Within UMMs, several methods apply OPD to one capability: SenseNova-U1.5 distills generation/editing velocities with understanding frozen~\cite{sensenova}, whereas Visual-OPSD and SelfThinker use Jensen--Shannon divergence (JSD) for understanding~\cite{visualopsd,selfthinker}. These advances motivate extending teacher feedback to both native prediction processes.
Joint approaches target both understanding and generation, but differ in how teacher feedback is transferred. CT-OPD reconstructs teacher-consistent states from teacher endpoints and student trajectory variables, including in its Gaussian/latent formulation~\cite{ctopd}. NLD-Uni distills understanding while fitting its discrete image student to teacher-refined editing outputs~\cite{nlduni}. IRIS-OPD directly matches frozen experts' token distributions at current-student autoregressive prefixes and velocities at the original continuous states sampled for generation and editing, within one native autoregressive--flow student. The pure joint objective combines token JSD with mean squared error (MSE) on velocities, without additional gold cross-entropy or flow-matching terms.

\section{IRIS-OPD}
\label{sec:method}

IRIS-OPD consolidates specialized expertise through a common principle: the student learns from expert predictions at states it actually visits. We instantiate this principle in both autoregressive and diffusion paradigms, matching next-token distributions for understanding and velocity fields for generation and editing. The resulting objectives jointly train a unified student. \Cref{fig:method} illustrates the framework.

\subsection{Problem Setup and Expert Routing}
\label{sec:native_states}

Consider a unified student with parameters $\theta$ that supports understanding, generation, and editing, indexed by $\tau\in\{U,G,E\}$. Each task supplies a condition: $c_U=(I,x)$ for an image and question, $c_G=x$ for a text prompt, and $c_E=(I_{\mathrm{src}},x)$ for a source image and editing instruction. We assign frozen experts $T_U$, $T_G$, and $T_E$ to the three tasks. During training, the task identity determines a fixed hard route, $\mathcal R(\tau)=T_\tau$, so each example receives supervision from its corresponding expert.

Routing specifies who supplies feedback; the student's sampling process determines where that feedback is applied, and its native prediction space determines the form that feedback takes. Under each task condition, the current student samples text prefixes through autoregressive decoding or image states along diffusion trajectories. At these same states, the assigned expert provides next-token distributions or velocity predictions, respectively. This construction lets distinct experts supervise a shared model while retaining the prediction space appropriate to each paradigm.

\subsection{Distillation for Autoregressive Text Generation}
\label{sec:teacher_feedback}

For image understanding, the student autoregressively samples an answer $y_r$ conditioned on an image and a question $c_r$. At response position $j$, its state is the generated prefix $h_{rj}=y_{r,<j}$. The understanding expert evaluates possible continuations of this same prefix. Over the full shared response vocabulary, the student and expert distributions are
\begin{equation}
p_{rj}=p_\theta(\cdot\mid c_r,h_{rj}),\qquad
q_{rj}=p_{T_U}(\cdot\mid c_r,h_{rj}).
\label{eq:token_predictions}
\end{equation}
We match these distributions with symmetric Jensen--Shannon divergence (JSD),
\begin{equation}
\begin{aligned}
D_{\mathrm{JS}}(p,q)
&=\tfrac12 D_{\mathrm{KL}}(p\Vert m)
 +\tfrac12 D_{\mathrm{KL}}(q\Vert m),\\
m&=\tfrac12(p+q).
\end{aligned}
\label{eq:jsd}
\end{equation}
Let $\mathcal I_U$ index all response positions $(r,j)$ collected in a training batch. The understanding objective is
\begin{equation}
\mathcal L_U=\frac{1}{|\mathcal I_U|}
\sum_{(r,j)\in\mathcal I_U}D_{\mathrm{JS}}(p_{rj},q_{rj}).
\label{eq:u_loss}
\end{equation}
Because the conditioning history comes from the student, the expert provides feedback on how to continue the answer the student has actually begun. The supervision therefore follows the student's evolving predictions, including histories that differ from reference answers.

\subsection{Distillation for Flow-Based Image Generation}
\label{sec:visual_distillation}

For image generation and editing, we formulate diffusion distillation in a flow-matching parameterization, where the native prediction is a velocity field over continuous image states. Starting from Gaussian noise, the current student follows
\begin{equation}
\frac{d z_\sigma}{d\sigma}
=v_\theta(z_\sigma,\sigma,c_\tau),\qquad
z_1\sim\mathcal N(0,I),
\label{eq:visual_trajectory}
\end{equation}
with $\sigma$ decreasing from $1$ to $0$. For editing, the source image stays fixed in $c_E$, while the target state is generated from independent noise.

We sample a state $s_r=(z_r,\sigma_r,c_r)$ from each trajectory and query the expert selected by its task, $T_{\tau_r}$, at this same student state. We assume compatible image-state spaces with known coordinate and time mappings. The expert velocity, expressed in the student's convention, is denoted $\widetilde v_{T_{\tau_r}}(s_r)$. The alignment preserves the sampled state, so the expert specifies how it would continue from the student's current position.

For collected generation and editing samples $\mathcal B_V$, we minimize
\begin{equation}
\mathcal L_V=\frac{1}{N_V}\sum_{r\in\mathcal B_V}
\left\|v_\theta(s_r)-\widetilde v_{T_{\tau_r}}(s_r)\right\|_2^2,
\label{eq:visual_loss}
\end{equation}
where $N_V$ is the total number of valid scalar coordinates in the collected image states $z_r$. Generation and editing thus share a diffusion distillation objective, while their conditions and routed experts determine the target velocities.

\subsection{Joint Distillation Objective}
\label{sec:joint_objective}

The autoregressive and flow-based objectives jointly optimize the unified student:
\begin{equation}
\mathcal L_{\text{IRIS-OPD}}
=\lambda_U\mathcal L_U+\lambda_V\mathcal L_V.
\label{eq:joint_opd}
\end{equation}
The nonnegative coefficients $\lambda_U$ and $\lambda_V$ balance the two distillation terms. Given the task inputs, expert predictions at student-sampled states supply the optimization targets, without requiring reference answers or target images as supervision. The resulting objective contains no additional reference cross-entropy or flow-matching loss. Sampled states and expert targets are held fixed during differentiation; gradients from both objectives update the same student parameters. The updated student then supplies the next collection of states.

Image-state alignment and loss aggregation are detailed in \cref{sec:teacher_alignment,sec:loss_aggregation}, respectively. IRIS-OPD therefore consolidates task-specific expertise in one student through autoregressive and flow-based distillation at states visited by the current student.

\section{Experiments}
\label{sec:experiments}

Our experiments evaluate whether expert distillation can improve understanding, generation, and editing within a single model. We first compare IRIS-OPD with supervised post-training, then examine the source of the distillation states and the effect of combining tasks.

\subsection{Experimental Setup}\label{sec:experimental_setup}

\paragraph{Student and teachers.}
We initialize the student from the BAGEL-7B-MoT~\cite{bagel}. We use three frozen task-specific teachers: Qwen2.5-VL-72B-Instruct~\cite{qwen25vl} for image understanding, Z-Image~\cite{zimage} for image generation, and FLUX.1 Kontext [dev]~\cite{kontext} for image editing. Teacher token distributions and velocity predictions are aligned with the student's native autoregressive and flow-based prediction spaces, respectively, as described in \cref{sec:method}.

\begin{table}[!ht]
\centering
\captionsetup{position=top,skip=4pt}
\caption{Training hyperparameters.}
\label{tab:training_settings}
\setlength{\tabcolsep}{4pt}
\renewcommand{\arraystretch}{1.12}
\scaleTableToWidth{\columnwidth}{%
\begin{tabular}{@{}lc@{}}
\toprule
\textbf{Hyperparameter} & \textbf{Value} \\
\midrule
Optimizer & AdamW ($\beta_1=0.9$, $\beta_2=0.95$) \\
Learning rate & $5\times10^{-6}$ \\
LR schedule & Cosine decay, 3-step linear warmup \\
Weight decay & 0.01 \\
Gradient clip & 1.0 \\
EMA decay & 0.995 \\
Training precision & BF16 \\
Random seed & 13 \\
Max response tokens & 8,192 \\
Max packed context tokens & 16,384 \\
\bottomrule
\end{tabular}%
}
\end{table}

\begin{table*}[!t]
\centering
\begingroup
\centering
\captionsetup{position=top,skip=4pt}
\caption{Image understanding results on general and reasoning benchmarks. Qwen2.5-VL-72B serves as the understanding teacher. SEED-Bench is evaluated on its image subset; MMMU-Pro reports the mean accuracy across the Standard and Vision settings, both evaluated with CoT. Bold and underlined scores indicate the best and second-best results, respectively, among BAGEL and its post-training variants.}
\label{tab:main_understanding}
\paperTableStyle
\fontsize{9}{10.8}\selectfont
\renewcommand{\arraystretch}{1.15}
\setlength{\tabcolsep}{2pt}
\setlength{\arrayrulewidth}{0.45pt}
\renewcommand{\benchhead}[1]{#1}
\scaleTableToWidth{\textwidth}{%
\setlength{\tablegroupwidth}{0pt}%
\measureGroupCell{\benchhead{BLINK}}%
\measureGroupCell{\benchhead{MMMU}}%
\measureGroupCell{\textbf{63.8}}%
\measureGroupCell{\textbf{55.1}}%
\measureGroupCell{\textbf{63.6}}%
\measureGroupCell{\textbf{56.7}}%
\measureGroupCell{\textbf{64.7}}%
\measureGroupCell{\textbf{59.0}}%
\measureGroupCell{\textbf{65.2}}%
\measureGroupCell{\textbf{55.7}}%
\measureGroupCell{56.3}%
\measureGroupCell{52.8}%
\measureGroupCell{63.2}%
\measureGroupCell{64.6}%
\begin{tabular}{@{}l|ccccccc|ccccc@{}}
\toprule[0.9pt]
 & \multicolumn{7}{c|}{\textbf{\benchhead{General benchmarks}}} & \multicolumn{5}{c}{\textbf{\benchhead{Reasoning benchmarks}}} \\[2pt]
Method & \benchhead{MMBench} & \benchhead{MMStar} & \benchhead{SEED-Bench} & \benchhead{MM-Vet} & \benchhead{MM-Vet v2} & \benchhead{OCRBench} & \groupcell{\benchhead{BLINK}} & \groupcell{\benchhead{MMMU}} & \benchhead{MMMU-Pro} & \benchhead{MATH-Vision} & \benchhead{MathVerse} & \benchhead{VisuLogic} \\[2pt]
\midrule
\multicolumn{13}{l}{\traininggroup{Understanding-only Models}} \\[1pt]
Qwen2.5-VL-7B & 83.6 & 65.1 & 76.4 & 63.9 & 54.8 & 884 & \groupcell{56.3} & \groupcell{52.8} & 38.4 & 25.0 & 45.3 & 25.7 \\
Qwen2.5-VL-72B & 88.1 & 71.9 & 79.2 & 75.1 & 66.2 & 884 & \groupcell{63.2} & \groupcell{64.6} & 51.6 & 39.8 & 52.1 & 25.1 \\
\specialrule{0.5pt}{3pt}{2pt}
BAGEL & \underline{85.1} & 65.4 & \underline{77.1} & 58.9 & 53.5 & 813 & \groupcell{63.8} & \groupcell{55.1} & 37.0 & 24.3 & 48.5 & \underline{30.0} \\
+ Reference-SFT & \underline{85.1} & 66.8 & 77.0 & \textbf{62.1} & \underline{53.9} & 827 & \groupcell{63.6} & \groupcell{\underline{56.7}} & 35.6 & 23.8 & 50.2 & 27.6 \\
+ Teacher-SFT & 85.0 & \underline{67.5} & \textbf{78.0} & 58.5 & \textbf{55.4} & \textbf{844} & \groupcell{\underline{64.7}} & \groupcell{\textbf{59.0}} & \underline{38.4} & \underline{30.2} & \textbf{54.5} & \textbf{31.0} \\
\jointrowband
\rowcolor{jointrow}[0pt][0pt]
\textbf{+ IRIS-OPD} & \textbf{85.2} & \textbf{67.7} & \textbf{78.0} & \underline{59.9} & \textbf{55.4} & \underline{843} & \groupcell{\textbf{65.2}} & \groupcell{55.7} & \textbf{39.1} & \textbf{31.3} & \underline{54.3} & \textbf{31.0} \\
\bottomrule[0.9pt]
\end{tabular}%
}
\par\endgroup

\vspace{10pt}
\begin{minipage}[t]{0.597\textwidth}
\vspace{0pt}
\begingroup
\centering
\captionsetup{position=top,skip=4pt}
\caption{Image generation and editing results. LongText-Bench scores are reported in EN/ZH order. Bold and underlined scores indicate the best and second-best results, respectively, among BAGEL and its post-training variants.}

\label{tab:main_visual}
\paperTableStyle
\fontsize{9}{10.8}\selectfont
\setlength{\tabcolsep}{1.3pt}
\renewcommand{\arraystretch}{1.1}
\renewcommand{\benchhead}[1]{{\fontsize{8}{9.6}\selectfont\shortstack{#1}}}
\setlength{\arrayrulewidth}{0.45pt}
\scaleTableToWidth{\linewidth}{%
\begin{tabular}{@{}l|cccc|cc@{}}
\toprule[0.9pt]
 & \multicolumn{4}{c|}{\textbf{\benchhead{Generation}}} & \multicolumn{2}{c}{\textbf{\benchhead{Editing}}} \\[2pt]
Method & \benchhead{GenEval} & \benchhead{GenEval 2} & \benchhead{DPG-Bench} & \benchhead{LongText-Bench} & \benchhead{GEdit-Bench-EN} & \benchhead{ImgEdit} \\[2pt]
\midrule
\multicolumn{7}{l}{\traininggroup{Generation-only Models}} \\[1pt]
Z-Image & 0.86 & 40.6 & 87.3 & 0.94 / 0.94 & \textemdash & \textemdash \\
FLUX.1 Kontext [dev] & \textemdash & \textemdash & \textemdash & \textemdash{} / \textemdash{} & 6.39 & 3.84 \\
\specialrule{0.5pt}{3pt}{2pt}
BAGEL & \textbf{0.86} & 22.6 & 85.0 & 0.37 / 0.31 & \underline{7.06} & \underline{3.45} \\
+ Reference-SFT & \underline{0.76} & 4.56 & 76.0 & 0.19 / 0.18 & 6.92 & 3.32 \\
+ Teacher-SFT & \textbf{0.86} & \underline{25.0} & \underline{86.4} & \underline{0.40} / \underline{0.34} & 6.95 & 3.43 \\
\jointrowband
\rowcolor{jointrow}[0pt][0pt]
\textbf{+ IRIS-OPD} & \textbf{0.86} & \textbf{28.7} & \textbf{87.4} & \textbf{0.42} / \textbf{0.36} & \textbf{7.13} & \textbf{3.68} \\
\bottomrule[0.9pt]
\end{tabular}%
}
\par\endgroup

\end{minipage}\hfill%
\begin{minipage}[t]{0.383\textwidth}
\vspace{0pt}
\begingroup
\centering
\captionsetup{position=top,skip=4pt}
\caption{Results on image generation and editing benchmarks that assess reasoning capabilities. All models are evaluated with thinking mode enabled. Bold and underlined scores indicate the best and second-best results, respectively.}
\label{tab:thinking_visual}
\paperTableStyle
\fontsize{9}{10.8}\selectfont
\setlength{\tabcolsep}{1.3pt}
\renewcommand{\arraystretch}{1.1}
\renewcommand{\benchhead}[1]{{\fontsize{8}{9.6}\selectfont\shortstack{#1}}}
\setlength{\arrayrulewidth}{0.45pt}
\renewcommand{\jointrowbandheight}{16.2pt}
\scaleTableToWidth{\linewidth}{%
\begin{tabular}{@{}>{\rule[-4.86pt]{0pt}{16.2pt}}l|cc|cc@{}}
\toprule[0.9pt]
\multicolumn{1}{@{}l|}{} & \multicolumn{2}{c|}{\textbf{\benchhead{Generation}}} & \multicolumn{2}{c}{\textbf{\benchhead{Editing}}} \\[2pt]
\multicolumn{1}{@{}l|}{Method} & \benchhead{WISE-Verified} & \benchhead{T2I-ReasonBench} & \benchhead{KRIS} & \benchhead{RISE} \\[2pt]
\midrule
BAGEL & \underline{0.65} & 51.0 & 65.3 & \underline{16.1} \\
+ Reference-SFT & 0.59 & 47.3 & 62.1 & 15.0 \\
+ Teacher-SFT & \textbf{0.66} & \underline{53.0} & \underline{66.0} & 11.7 \\
\jointrowband
\rowcolor{jointrow}[0pt][0pt]
\textbf{+ IRIS-OPD} & \textbf{0.66} & \textbf{53.2} & \textbf{68.3} & \textbf{17.2} \\
\bottomrule[0.9pt]
\end{tabular}%
}
\par\endgroup

\end{minipage}
\end{table*}

\paragraph{Training data.}
For image understanding, we use 57,600 image and question pairs from FineVision~\cite{finevision_data} and LLaVA-OneVision-1.5-Instruct-Data~\cite{llava_ov15_data}. For image generation, we use 38,239 text and image pairs from BLIP3o-60k~\cite{blip3o}. For image editing, we use 25,000 editing triplets from OmniEdit-Filtered-1.2M~\cite{omniedit_data}. For each task, all compared methods use identical training inputs and follow the same fixed sampling sequence. Details of data selection, filtering, and target construction are provided in \cref{sec:data_construction}.

\paragraph{Baselines.}
Our main experiments compare IRIS-OPD with two SFT baselines. \textit{Reference-SFT} uses dataset-provided answers and target images as supervision, whereas \textit{Teacher-SFT} uses answers and images generated by the corresponding teachers. Both baselines use the student's native objectives: cross-entropy for image understanding and flow matching for image generation and editing.

\paragraph{Protocol.}
We train each post-training variant for 800 optimization steps. Joint training uses a global batch size of 192, comprising 96 understanding, 48 generation, and 48 editing examples per step. IRIS-OPD uses $\lambda_U=\lambda_V=1$ in \cref{eq:joint_opd} and generates fresh rollouts from the current student before each update. All runs are conducted on 48 NVIDIA H20 GPUs. IRIS-OPD uses an additional 16 GPUs for teacher inference. \Cref{tab:training_settings} summarizes the training hyperparameters. Additional training details and evaluation protocols are provided in \cref{sec:implementation,sec:evaluation_protocol}, respectively.

\subsection{Main Results}
\label{sec:main_results}

\begin{figure*}[!t]
\centering
\includegraphics[width=\textwidth]{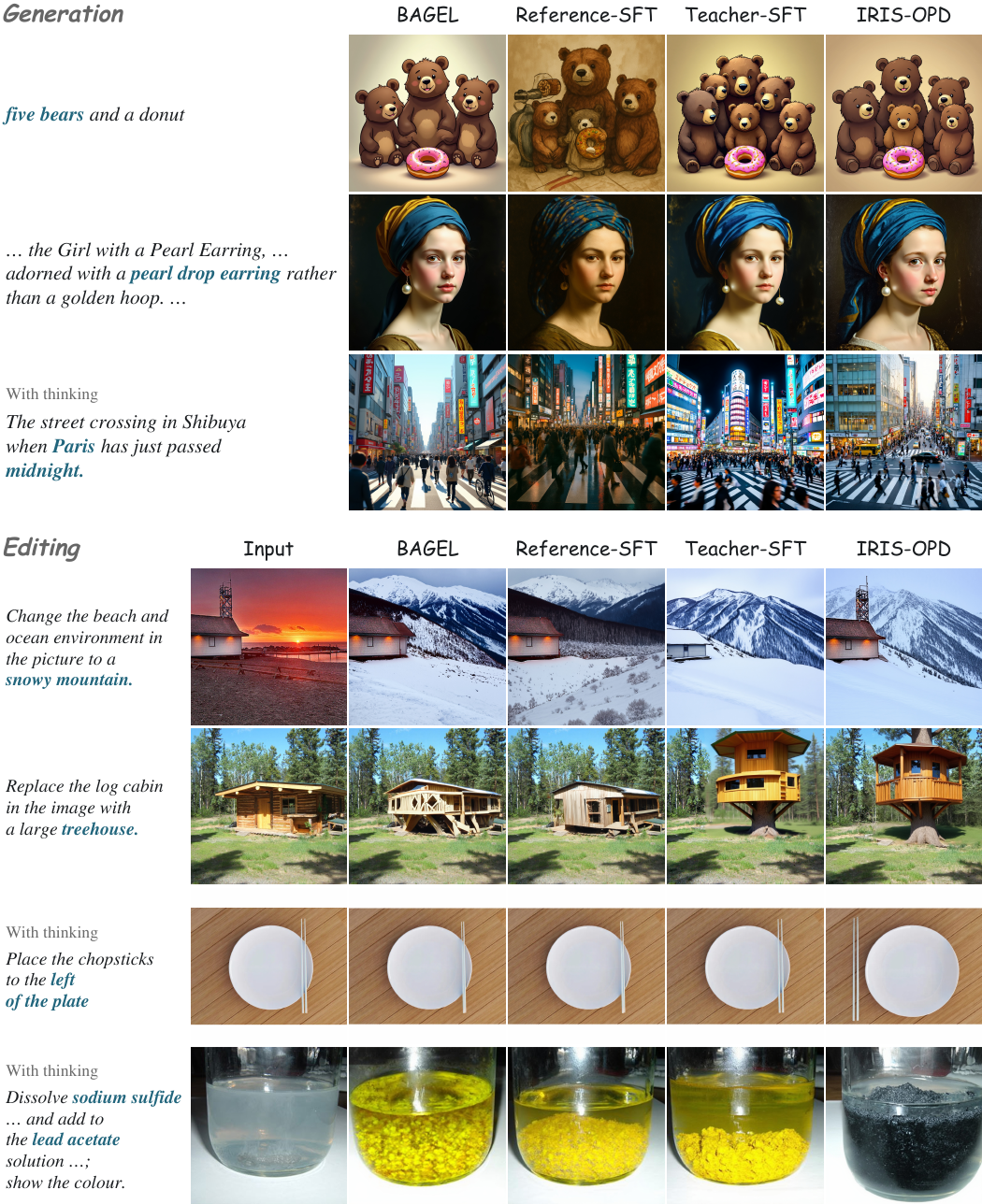}
\caption{Qualitative comparisons of image generation (top) and editing (bottom). Best viewed on screen.}
\label{fig:qualitative}
\end{figure*}

\begin{figure*}[!t]
\centering
\includegraphics[width=.99\textwidth]{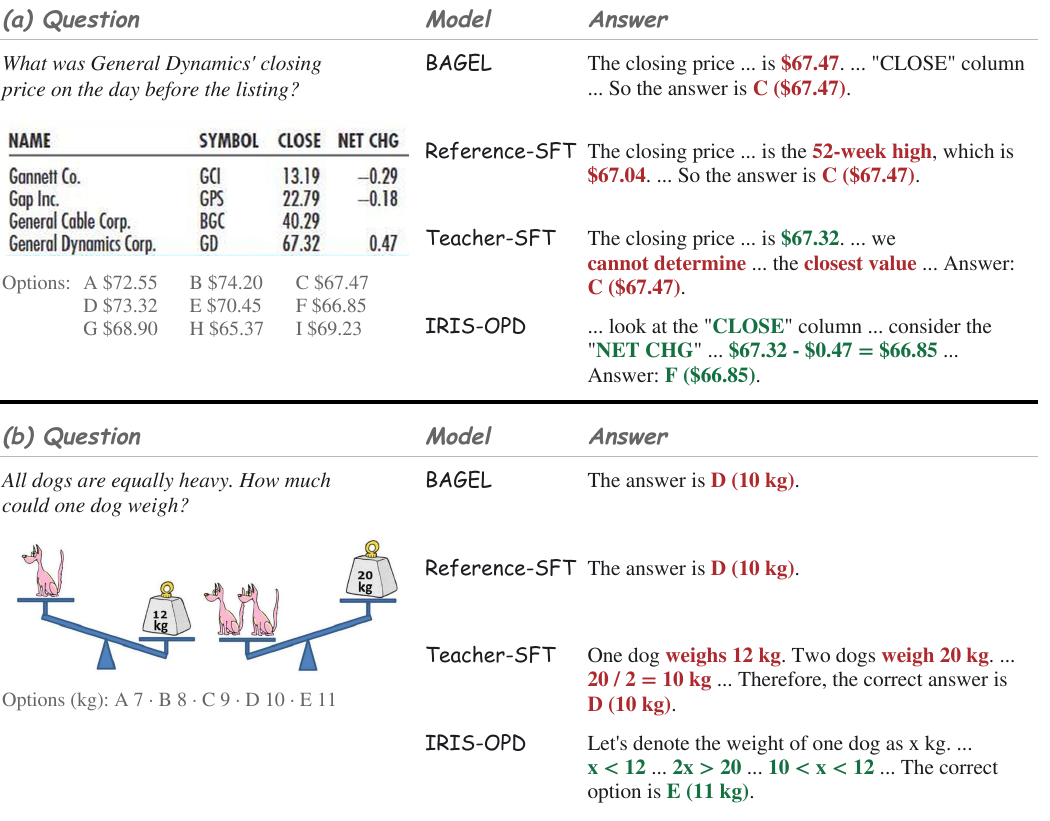}
\caption{Qualitative comparisons of visual understanding and reasoning across methods. Ellipses (\ldots) denote omitted text. Red and green indicate incorrect and correct content, respectively. Best viewed on screen.}
\label{fig:understanding_examples}
\end{figure*}


\paragraph{Understanding.}
We evaluate general visual understanding on seven benchmarks covering multimodal comprehension~\cite{mmbench,mmstar,seedbench,mmvet,mmvetv2}, text recognition~\cite{ocrbench}, and fine-grained visual perception~\cite{blink}. We further assess multidisciplinary~\cite{mmmu,mmmupro}, mathematical~\cite{mathvision,mathverse}, and logical reasoning~\cite{visulogic} on five visual reasoning benchmarks. Among BAGEL and its post-training variants, IRIS-OPD achieves the best or tied-best result on eight benchmarks and improves over BAGEL on all 12 benchmarks (\cref{tab:main_understanding}). Reference-SFT yields mixed changes, including regressions on several reasoning benchmarks. By using supervision from external teachers, Teacher-SFT outperforms Reference-SFT on all five reasoning benchmarks without requiring dataset-provided ground-truth answers, highlighting the importance of effective supervision targets. With the same training inputs and teachers, IRIS-OPD achieves broader improvements than Teacher-SFT, suggesting that effective transfer also depends on how teacher feedback is applied. Qualitative comparisons are provided in \cref{fig:understanding_examples}.

\paragraph{Generation and editing.}
We evaluate generation and editing across six benchmarks covering compositional prompt following (GenEval~\cite{geneval} and GenEval 2~\cite{geneval2}), detailed prompt following (DPG-Bench~\cite{dpgbench}), bilingual text rendering (LongText-Bench~\cite{longtextbench}), and instruction-based image editing (GEdit-Bench~\cite{geditbench} and ImgEdit~\cite{imgedit}). \Cref{tab:main_visual} shows that IRIS-OPD matches or exceeds BAGEL across all evaluations, improving nearly all reported metrics. Reference-SFT underperforms BAGEL across all image generation and editing benchmarks. Teacher-SFT improves generation but remains below BAGEL on both editing benchmarks, whereas IRIS-OPD strengthens generation and editing together. This contrast shows that teacher-generated targets alone do not reproduce the benefits of joint distillation. Together with the understanding results, these findings demonstrate that IRIS-OPD supports broad improvements across all three tasks within a single model, while the SFT baselines yield uneven gains across tasks. Qualitative comparisons are provided in \cref{fig:qualitative}.

\paragraph{Generation and editing with thinking.}
We further evaluate knowledge- and reasoning-intensive generation on WISE-Verified~\cite{wise} and T2I-ReasonBench~\cite{t2ireasonbench}, and editing on KRIS-Bench~\cite{kris} and RISE~\cite{rise}, with BAGEL's native thinking mode~\cite{bagel} enabled for all compared variants. IRIS-OPD achieves the best or tied-best performance on all 4 benchmarks (\cref{tab:thinking_visual}). We hypothesize that IRIS-OPD helps the student integrate the teachers' complementary expertise. In this interpretation, distillation from the understanding teacher helps the student use knowledge and reasoning to infer what an output image should depict, while distillation from the generation and editing teachers develops its ability to realize that content visually. Jointly acquiring these capabilities may therefore help the student translate its reasoning into images that better satisfy the task's semantic requirements. Qualitative comparisons are provided in \cref{fig:qualitative}.

\subsection{Where Should We Query the Teachers?}
\label{sec:state_sources}

\begin{table}[!t]
\centering
\captionsetup{position=top,skip=4pt}
\caption{Effect of distillation-state sources. Bold marks the best score, including ties.}
\label{tab:state_sources}
\paperTableStyle
\fontsize{9}{10.8}\selectfont
\renewcommand{\arraystretch}{1.2}
\setlength{\tabcolsep}{1.3pt}
\setlength{\arrayrulewidth}{0.45pt}
\renewcommand{\benchhead}[1]{{\fontsize{8}{9.6}\selectfont\shortstack{#1}}}
\setlength{\tablegroupwidth}{0pt}%
\measureGroupCell{+ Student-KD}%
\measureGroupCell{+ Teacher-KD}%
\measureGroupCell{+ Reference-KD}%
\scaleTableToWidth{\columnwidth}{%
\begin{tabular}{@{}l|cccccc@{}}
\toprule[0.9pt]
 & \multicolumn{2}{c}{\textbf{\benchhead{Understanding}}}
 & \multicolumn{2}{c}{\textbf{\benchhead{Generation}}}
 & \multicolumn{2}{c}{\textbf{\benchhead{Editing}}} \\[2pt]
\makebox[\tablegroupwidth][l]{Method}
 & \benchhead{MMStar}
 & \benchhead{MMMU-Pro}
 & \benchhead{GenEval 2}
 & \benchhead{WISE-Verified}
 & \benchhead{ImgEdit}
 & \benchhead{RISE} \\[2pt]
\midrule
BAGEL & 65.4 & 37.0 & 22.6 & 0.65 & 3.45 & 16.1 \\
\midrule
\multicolumn{7}{@{}l@{}}{\textit{Off-policy methods}} \\
+ Student-KD & \textbf{67.9} & 37.6 & 27.7 & 0.65 & \textbf{3.68} & 14.4 \\
+ Teacher-KD & 66.2 & 38.4 & 24.5 & 0.64 & 3.44 & 10.3 \\
+ Reference-KD & 67.3 & 37.7 & 28.4 & 0.65 & 3.58 & 15.8 \\
\midrule
\multicolumn{7}{@{}l@{}}{\textit{On-policy method}} \\
\jointrowband
\rowcolor{jointrow}[0pt][0pt]
\textbf{+ IRIS-OPD} & 67.7 & \textbf{39.1} & \textbf{28.7}
 & \textbf{0.66} & \textbf{3.68} & \textbf{17.2} \\
\bottomrule[0.9pt]
\end{tabular}%
}
\end{table}

IRIS-OPD queries teachers at states generated online by the current student. We examine this design through a controlled ablation in which the source of distillation states is the only variable. Student-KD uses cached rollouts from the frozen initial student. Teacher-KD and Reference-KD use text prefixes from teacher-generated answers and dataset references, respectively, and construct image states by adding noise to the corresponding encoded endpoint images. These three controls are off-policy: their states are not sampled from the evolving student. All variants query their task-specific teachers at the resulting states, with text and image state sources varied together; construction details are provided in \cref{sec:distillation_controls}. \Cref{tab:state_sources} reports results on 6 benchmarks covering general and reasoning capabilities across understanding, generation, and editing, with complete results provided in \cref{sec:complete_results}. IRIS-OPD performs comparably to Student-KD on the general benchmarks while achieving higher scores on all three reasoning benchmarks. It also outperforms Teacher-KD and Reference-KD on all six benchmarks, supporting the value of student-generated states for distillation. Rollouts from the frozen initial student already provide an effective basis for transfer, while updating the sampling model yields further gains by directing teacher feedback to states visited by the evolving student.

\begin{table}[!h]
\centering
\captionsetup{position=top,skip=4pt}
\caption{Joint versus task-specific distillation. U-OPD trains understanding; GE-OPD trains generation and editing. Bold marks the best score, including ties. Complete results appear in \cref{sec:complete_results}.}
\label{tab:task_composition}
\paperTableStyle
\fontsize{9}{10.8}\selectfont
\renewcommand{\arraystretch}{1.2}
\setlength{\tabcolsep}{1.3pt}
\setlength{\arrayrulewidth}{0.45pt}
\renewcommand{\benchhead}[1]{{\fontsize{8}{9.6}\selectfont\shortstack{#1}}}
\setlength{\tablegroupwidth}{0pt}%
\measureGroupCell{+ U-OPD}%
\measureGroupCell{+ GE-OPD}%
\measureGroupCell{\textbf{+ IRIS-OPD}}%
\scaleTableToWidth{\columnwidth}{%
\begin{tabular}{@{}l|cccccc@{}}
\toprule[0.9pt]
 & \multicolumn{2}{c}{\textbf{\benchhead{Understanding}}} & \multicolumn{2}{c}{\textbf{\benchhead{Generation}}} & \multicolumn{2}{c}{\textbf{\benchhead{Editing}}} \\[2pt]
\makebox[\tablegroupwidth][l]{Method} & \benchhead{MMStar} & \benchhead{MMMU-Pro} & \benchhead{GenEval 2} & \benchhead{WISE-Verified} & \benchhead{ImgEdit} & \benchhead{RISE} \\[2pt]
\midrule
BAGEL & 65.4 & 37.0 & 22.6 & 0.65 & 3.45 & 16.1 \\
+ U-OPD & \textbf{68.8} & 37.6 & 22.3 & 0.63 & 3.46 & 11.4 \\
+ GE-OPD & 65.3 & 37.4 & \textbf{29.9} & 0.65 & \textbf{3.69} & 16.1 \\
\jointrowband
\rowcolor{jointrow}[0pt][0pt]
\textbf{+ IRIS-OPD} & 67.7 & \textbf{39.1} & 28.7 & \textbf{0.66} & 3.68 & \textbf{17.2} \\
\bottomrule[0.9pt]
\end{tabular}%
}
\end{table}

\begin{figure}[!ht]
\centering
\includegraphics[width=\linewidth]{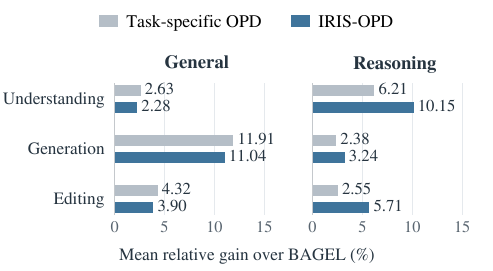}
\caption{Mean relative gains over BAGEL across all 22 benchmarks. Task-specific OPD denotes U-OPD for understanding and GE-OPD for generation and editing. Each bar averages per-benchmark percentage gains within a group, with BAGEL at zero.}
\label{fig:joint_distillation_gap}
\end{figure}

\subsection{How Close to Task-Specific Performance?}
\label{sec:joint_analysis}

To assess how closely a single jointly distilled student matches the performance attained through task-specific training, we compare it with two on-policy distillation specialists: U-OPD as the understanding reference and GE-OPD as the generation and editing reference.
\Cref{tab:task_composition} reports six benchmarks spanning general and reasoning capabilities across the three tasks, with complete results in \cref{sec:complete_results}. IRIS-OPD retains most of the corresponding specialists' gains on general tasks and surpasses them on all three reasoning benchmarks. The same pattern holds across the full 22-benchmark suite (\cref{fig:joint_distillation_gap}): gains in general capabilities remain close to those of the corresponding specialists, while reasoning gains are larger in all three tasks. 
Joint distillation thus consolidates task-specific improvements in one student and further improves reasoning across tasks.

\section{Conclusion}
\label{sec:conclusion}

IRIS-OPD shows how task-specific teacher feedback can strengthen understanding, generation, and editing within an already capable unified model. It combines autoregressive next-token distribution matching and flow-velocity matching at states visited by the current student, using teacher predictions in place of dataset-provided reference targets. Experiments on BAGEL show broad improvements across understanding, generation, and editing, with on-policy feedback and joint training bringing further reasoning gains. These findings suggest a new direction for post-training unified multimodal models that combine autoregressive and diffusion processes.

{\small
\bibliographystyle{ieeenat_fullname}
\bibliography{main}

@article{bagel,
  title={Emerging Properties in Unified Multimodal Pretraining},
  author={Chaorui Deng and Deyao Zhu and Kunchang Li and Chenhui Gou and Feng Li and Zeyu Wang and Shu Zhong and Weihao Yu and Xiaonan Nie and Ziang Song and Guang Shi and Haoqi Fan},
  journal={arXiv preprint arXiv:2505.14683},
  year={2025},
  url={https://arxiv.org/abs/2505.14683}
}

@article{emu3,
  title={Multimodal Learning with Next-Token Prediction for Large Multimodal Models},
  author={Xinlong Wang and Yufeng Cui and Jinsheng Wang and Fan Zhang and others},
  journal={Nature},
  volume={650},
  pages={327--333},
  year={2026},
  doi={10.1038/s41586-025-10041-x},
  url={https://www.nature.com/articles/s41586-025-10041-x}
}

@inproceedings{showo2,
  title={{Show-o2}: Improved Native Unified Multimodal Models},
  author={Xie, Jinheng and Yang, Zhenheng and Shou, Mike Zheng},
  booktitle={Advances in Neural Information Processing Systems},
  pages={47490--47518},
  year={2025},
  url={https://proceedings.neurips.cc/paper_files/paper/2025/hash/43e8fd8b9581faa71a6a61602bc28435-Abstract-Conference.html},
  volume={38},
  doi={10.52202/085713-1584}
}

@article{sensenova,
  title={{SenseNova-U1.5}: Towards Native Unified Visual Intelligence},
  author={Haiwen Diao and Jiahao Wang and Chenjing Ding and Hanming Deng and Jiangnan Chen and Ruixi Zhang and Ruohui Wang and Wenwen Tong and Xiangyu Fan and Yubo Wang and others},
  journal={arXiv preprint arXiv:2609.11929},
  year={2026},
  url={https://arxiv.org/abs/2609.11929}
}

@inproceedings{gkd,
  title={On-Policy Distillation of Language Models: Learning from Self-Generated Mistakes},
  author={Rishabh Agarwal and Nino Vieillard and Yongchao Zhou and Piotr Stanczyk and Sabela Ramos Garea and Matthieu Geist and Olivier Bachem},
  booktitle={International Conference on Learning Representations},
  year={2024},
  url={https://proceedings.iclr.cc/paper_files/paper/2024/hash/5be69a584901a26c521c2b51e40a4c20-Abstract-Conference.html},
  pages={21246--21263}
}

@inproceedings{inputperturbation,
  title={Input Perturbation Reduces Exposure Bias in Diffusion Models},
  author={Mang Ning and Enver Sangineto and Angelo Porrello and Simone Calderara and Rita Cucchiara},
  booktitle={Proceedings of the 40th International Conference on Machine Learning},
  series={Proceedings of Machine Learning Research},
  volume={202},
  pages={26245--26265},
  publisher={PMLR},
  year={2023},
  url={https://proceedings.mlr.press/v202/ning23a.html}
}

@article{diffusionopd,
  title={{DiffusionOPD}: A Unified Perspective of On-Policy Distillation in Diffusion Models},
  author={Quanhao Li and Junqiu Yu and Kaixun Jiang and Yujie Wei and Zhen Xing and Pandeng Li and Ruihang Chu and Shiwei Zhang and Yu Liu and Zuxuan Wu},
  journal={arXiv preprint arXiv:2605.15055},
  year={2026},
  url={https://arxiv.org/abs/2605.15055}
}

@article{ctopd,
  title={{CT-OPD}: Counterfactual Trace On-Policy Distillation for Diffusion Vision-Language Models},
  author={Long Qian and Bingke Zhu and Jiaqi Wei and Yu Li and Yingying Chen and Jinqiao Wang},
  journal={arXiv preprint arXiv:2609.32781},
  year={2026},
  url={https://arxiv.org/abs/2609.32781}
}

@article{nlduni,
  title={Nemotron-Labs-Diffusion-Uni: Elastic Self-Refining Unified Diffusion LLM with Cross-Paradigm On-Policy Distillation},
  author={Shufan Li and Hanrong Ye and Greg Heinrich and Yonggan Fu and Haotian Zhang and Sifei Liu and Aditya Grover and Pavlo Molchanov},
  journal={arXiv preprint arXiv:2610.36466},
  year={2026},
  url={https://arxiv.org/abs/2610.36466}
}

@article{visualopsd,
  title={{Visual-OPSD}: Cross-Modal On-Policy Self-Distillation for Efficient Unified Multimodal Reasoning},
  author={Pengyu Li and Zhitao Gao and Lingling Zhang and Muye Huang and Yuanming Li and Zesheng Yang and Fangzhi Xu and Jun Liu},
  journal={arXiv preprint arXiv:2606.18974},
  year={2026},
  url={https://arxiv.org/abs/2606.18974}
}

@article{prism,
  title={{Prism}: Bidirectional Self-Teaching for Unified Multimodal Models},
  author={Peng Zhang and Qian Chen and Xianyin Zhang and Yimin Tian and Ruite Fei and Dongyi Lv and Lifan Guo and Chi Zhang and Shuai Liu},
  journal={arXiv preprint arXiv:2611.06343},
  year={2026},
  url={https://arxiv.org/abs/2611.06343}
}

@article{qwen25vl,
  title={{Qwen2.5-VL} Technical Report},
  author={Shuai Bai and Keqin Chen and Xuejing Liu and others},
  journal={arXiv preprint arXiv:2502.13923},
  year={2025},
  url={https://arxiv.org/abs/2502.13923}
}

@article{zimage,
  title={{Z-Image}: An Efficient Image Generation Foundation Model with Single-Stream Diffusion Transformer},
  author={{Z-Image Team}},
  journal={arXiv preprint arXiv:2511.22699},
  year={2025},
  url={https://arxiv.org/abs/2511.22699}
}

@article{kontext,
  title={{FLUX.1 Kontext}: Flow Matching for In-Context Image Generation and Editing in Latent Space},
  author={{Black Forest Labs} and Stephen Batifol and Andreas Blattmann and Frederic Boesel and Saksham Consul and Cyril Diagne and Tim Dockhorn and Jack English and Zion English and Patrick Esser and Sumith Kulal and Kyle Lacey and Yam Levi and Cheng Li and Dominik Lorenz and Jonas M{\"u}ller and Dustin Podell and Robin Rombach and Harry Saini and Axel Sauer and Luke Smith},
  journal={arXiv preprint arXiv:2506.15742},
  year={2025},
  url={https://arxiv.org/abs/2506.15742}
}

@inproceedings{mathvision,
  title={Measuring Multimodal Mathematical Reasoning with {MATH-Vision} Dataset},
  author={Wang, Ke and Pan, Junting and Shi, Weikang and Lu, Zimu and Ren, Houxing and Zhou, Aojun and Zhan, Mingjie and Li, Hongsheng},
  booktitle={Advances in Neural Information Processing Systems},
  year={2024},
  url={https://proceedings.neurips.cc/paper_files/paper/2024/hash/ad0edc7d5fa1a783f063646968b7315b-Abstract-Datasets_and_Benchmarks_Track.html},
  volume={37},
  pages={95095--95169}
}

@article{geneval2,
  title={{GenEval 2}: Addressing Benchmark Drift in Text-to-Image Evaluation},
  author={Kamath, Amita and Chang, Kai-Wei and Krishna, Ranjay and Zettlemoyer, Luke and Hu, Yushi and Ghazvininejad, Marjan},
  journal={arXiv preprint arXiv:2512.16853},
  year={2025},
  url={https://arxiv.org/abs/2512.16853}
}

@inproceedings{imgedit,
  title={{ImgEdit}: A Unified Image Editing Dataset and Benchmark},
  author={Ye, Yang and He, Xianyi and Li, Zongjian and Lin, Bin and Yuan, Shenghai and Yan, Zhiyuan and Hou, Bohan and Yuan, Li},
  year={2025},
  url={https://proceedings.neurips.cc/paper_files/paper/2025/hash/bec783f119b969772c35243b1c801090-Abstract-Datasets_and_Benchmarks_Track.html},
  booktitle={Advances in Neural Information Processing Systems},
  volume={38},
  doi={10.52202/085713-4387}
}

@inproceedings{mathverse,
  title={{MathVerse}: Does Your Multi-modal {LLM} Truly See the Diagrams in Visual Math Problems?},
  author={Zhang, Renrui and Jiang, Dongzhi and Zhang, Yichi and Lin, Haokun and Guo, Ziyu and Qiu, Pengshuo and Zhou, Aojun and Lu, Pan and Chang, Kai-Wei and Qiao, Yu and Gao, Peng and Li, Hongsheng},
  booktitle={European Conference on Computer Vision},
  year={2024},
  url={https://www.ecva.net/papers/eccv_2024/papers_ECCV/papers/01270.pdf},
  pages={169--186},
  doi={10.1007/978-3-031-73242-3_10}
}

@inproceedings{mmmupro,
  title={{MMMU-Pro}: A More Robust Multi-discipline Multimodal Understanding Benchmark},
  author={Yue, Xiang and Zheng, Tianyu and Ni, Yuansheng and Wang, Yubo and Zhang, Kai and Tong, Shengbang and Sun, Yuxuan and Yu, Botao and Zhang, Ge and Sun, Huan and Su, Yu and Chen, Wenhu and Neubig, Graham},
  booktitle={Proceedings of the 63rd Annual Meeting of the Association for Computational Linguistics (Volume 1: Long Papers)},
  year={2025},
  url={https://aclanthology.org/2025.acl-long.736/},
  pages={15134--15186},
  doi={10.18653/v1/2025.acl-long.736}
}

@inproceedings{finevision_data,
  title={{FineVision}: Open Data Is All You Need},
  author={Wiedmann, Luis and Zohar, Orr and Mahla, Amir and Wang, Xiaohan and Li, Rui and Frere, Thibaud and von Werra, Leandro and Gosthipaty, Aritra Roy and Marafioti, Andr{\'e}s},
  booktitle={Advances in Neural Information Processing Systems},
  year={2026},
  url={https://neurips.cc/virtual/2026/poster/139537}
}

@article{llava_ov15_data,
  title={{LLaVA-OneVision-1.5}: Fully Open Framework for Democratized Multimodal Training},
  author={An, Xiang and Xie, Yin and Yang, Kaicheng and Zhang, Wenkang and Zhao, Xiuwei and Cheng, Zheng and Wang, Yirui and Xu, Songcen and Chen, Changrui and Zhu, Didi and Wu, Chunsheng and Tan, Huajie and Li, Chunyuan and Yang, Jing and Yu, Jie and Wang, Xiyao and Qin, Bin and Wang, Yumeng and Yan, Zizhen and Feng, Ziyong and Liu, Ziwei and Li, Bo and Deng, Jiankang},
  journal={arXiv preprint arXiv:2509.23661},
  year={2025},
  url={https://arxiv.org/abs/2509.23661}
}

@inproceedings{omniedit_data,
  title={{OmniEdit}: Building Image Editing Generalist Models Through Specialist Supervision},
  author={Wei, Cong and Xiong, Zheyang and Ren, Weiming and Du, Xeron and Zhang, Ge and Chen, Wenhu},
  booktitle={International Conference on Learning Representations},
  pages={259--271},
  year={2025},
  url={https://proceedings.iclr.cc/paper_files/paper/2025/hash/0113ef4642264adc2e6924a3cbbdf532-Abstract-Conference.html}
}

@inproceedings{rise,
  title={Envisioning Beyond the Pixels: Benchmarking Reasoning-Informed Visual Editing},
  author={Zhao, Xiangyu and Zhang, Peiyuan and Tang, Kexian and Zhu, Xiaorong and Li, Hao and Chai, Wenhao and Zhang, Zicheng and Xia, Renqiu and Zhai, Guangtao and Yan, Junchi and Yang, Hua and Yang, Xue and Duan, Haodong},
  year={2025},
  url={https://proceedings.neurips.cc/paper_files/paper/2025/hash/fe79898dcf078ec54b6feeea10ebb751-Abstract-Datasets_and_Benchmarks_Track.html},
  booktitle={Advances in Neural Information Processing Systems},
  volume={38},
  doi={10.52202/085713-5791}
}

@inproceedings{kris,
  title={{KRIS-Bench}: Benchmarking Next-Level Intelligent Image Editing Models},
  author={Wu, Yongliang and Li, Zonghui and Hu, Xinting and Ye, Xinyu and Zeng, Xianfang and Yu, Gang and Zhu, Wenbo and Schiele, Bernt and Yang, Ming-Hsuan and Yang, Xu},
  year={2025},
  url={https://proceedings.neurips.cc/paper_files/paper/2025/hash/e619b285582fb12f4c3de3a507b8b99c-Abstract-Datasets_and_Benchmarks_Track.html},
  booktitle={Advances in Neural Information Processing Systems},
  volume={38},
  doi={10.52202/085713-5242}
}

@article{t2ireasonbench,
  title={{T2I-ReasonBench}: Benchmarking Reasoning-Informed Text-to-Image Generation},
  author={Sun, Kaiyue and Fang, Rongyao and Duan, Chengqi and Liu, Xian and Liu, Xihui},
  journal={arXiv preprint arXiv:2508.17472},
  year={2025},
  url={https://arxiv.org/abs/2508.17472}
}

@inproceedings{wise,
  title={{WISE}: World Knowledge-Informed Semantic Evaluation for Text-to-Image Generation},
  author={Niu, Yuwei and Ning, Munan and Zheng, Mengren and Jin, Weiyang and Lin, Bin and Jin, Peng and Liao, Jiaqi and Feng, Chaoran and Meng, Fanqing and Ning, Kun-Peng and Zhu, Bin and Yuan, Li},
  booktitle={Forty-third International Conference on Machine Learning},
  year={2026},
  url={https://icml.cc/virtual/2026/poster/62614}
}

@inproceedings{mmbench,
  title={{MMBench}: Is Your Multi-modal Model an All-around Player?},
  author={Liu, Yuan and Duan, Haodong and Zhang, Yuanhan and Li, Bo and Zhang, Songyang and Zhao, Wangbo and Yuan, Yike and Wang, Jiaqi and He, Conghui and Liu, Ziwei and others},
  booktitle={European Conference on Computer Vision},
  pages={216--233},
  year={2024},
  organization={Springer},
  url={https://www.ecva.net/papers/eccv_2024/papers_ECCV/html/959_ECCV_2024_paper.php},
  doi={10.1007/978-3-031-72658-3_13}
}

@article{seedbench,
  title={{SEED-Bench}: Benchmarking Multimodal {LLMs} with Generative Comprehension},
  author={Li, Bohao and Wang, Rui and Wang, Guangzhi and Ge, Yuying and Ge, Yixiao and Shan, Ying},
  journal={arXiv preprint arXiv:2307.16125},
  year={2023},
  url={https://arxiv.org/abs/2307.16125}
}

@inproceedings{mmstar,
  title={Are We on the Right Way for Evaluating Large Vision-Language Models?},
  author={Chen, Lin and Li, Jinsong and Dong, Xiaoyi and Zhang, Pan and Zang, Yuhang and Chen, Zehui and Duan, Haodong and Wang, Jiaqi and Qiao, Yu and Lin, Dahua and Zhao, Feng},
  year={2024},
  url={https://proceedings.neurips.cc/paper_files/paper/2024/hash/2f8ee6a3d766b426d2618e555b5aeb39-Abstract-Conference.html},
  booktitle={Advances in Neural Information Processing Systems},
  volume={37},
  pages={27056--27087},
  doi={10.52202/079017-0850}
}

@inproceedings{mmvet,
  title={{MM-Vet}: Evaluating Large Multimodal Models for Integrated Capabilities},
  author={Yu, Weihao and Yang, Zhengyuan and Li, Linjie and Wang, Jianfeng and Lin, Kevin and Liu, Zicheng and Wang, Xinchao and Wang, Lijuan},
  booktitle={International Conference on Machine Learning},
  year={2024},
  organization={PMLR},
  url={https://proceedings.mlr.press/v235/yu24o.html},
  volume={235},
  pages={57730--57754}
}

@article{mmvetv2,
  title={{MM-Vet v2}: A Challenging Benchmark to Evaluate Large Multimodal Models for Integrated Capabilities},
  author={Weihao Yu and Zhengyuan Yang and Lingfeng Ren and Linjie Li and Jianfeng Wang and Kevin Lin and Chung-Ching Lin and Zicheng Liu and Lijuan Wang and Xinchao Wang},
  journal={arXiv preprint arXiv:2408.00765},
  year={2024},
  url={https://arxiv.org/abs/2408.00765}
}

@article{ocrbench,
  title={{OCRBench}: On the Hidden Mystery of {OCR} in Large Multimodal Models},
  author={Liu, Yuliang and Li, Zhang and Huang, Mingxin and Yang, Biao and Yu, Wenwen and Li, Chunyuan and Yin, Xu-Cheng and Liu, Cheng-Lin and Jin, Lianwen and Bai, Xiang},
  journal={Science China Information Sciences},
  volume={67},
  number={12},
  year={2024},
  doi={10.1007/s11432-024-4235-6},
  url={https://doi.org/10.1007/s11432-024-4235-6},
  pages={220102}
}

@inproceedings{blink,
  title={{BLINK}: Multimodal Large Language Models Can See but Not Perceive},
  author={Fu, Xingyu and Hu, Yushi and Li, Bangzheng and Feng, Yu and Wang, Haoyu and Lin, Xudong and Roth, Dan and Smith, Noah A and Ma, Wei-Chiu and Krishna, Ranjay},
  year={2024},
  url={https://www.ecva.net/papers/eccv_2024/papers_ECCV/html/3356_ECCV_2024_paper.php},
  booktitle={European Conference on Computer Vision},
  pages={148--166},
  doi={10.1007/978-3-031-73337-6_9}
}

@inproceedings{mmmu,
  title={{MMMU}: A Massive Multi-discipline Multimodal Understanding and Reasoning Benchmark for Expert {AGI}},
  author={Xiang Yue and Yuansheng Ni and Kai Zhang and Tianyu Zheng and Ruoqi Liu and Ge Zhang and Samuel Stevens and Dongfu Jiang and Weiming Ren and Yuxuan Sun and Cong Wei and Botao Yu and Ruibin Yuan and Renliang Sun and Ming Yin and Boyuan Zheng and Zhenzhu Yang and Yibo Liu and Wenhao Huang and Huan Sun and Yu Su and Wenhu Chen},
  booktitle={Proceedings of CVPR},
  year={2024},
  url={https://openaccess.thecvf.com/content/CVPR2024/html/Yue_MMMU_A_Massive_Multi-discipline_Multimodal_Understanding_and_Reasoning_Benchmark_for_CVPR_2024_paper.html},
  pages={9556--9567}
}

@article{visulogic,
  title={{VisuLogic}: A Benchmark for Evaluating Visual Reasoning in Multi-modal Large Language Models},
  author={Xu, Weiye and Wang, Jiahao and Wang, Weiyun and Chen, Zhe and Zhou, Wengang and Yang, Aijun and Lu, Lewei and Li, Houqiang and Wang, Xiaohua and Zhu, Xizhou and Wang, Wenhai and Dai, Jifeng and Zhu, Jinguo},
  journal={arXiv preprint arXiv:2504.15279},
  year={2025},
  url={https://arxiv.org/abs/2504.15279}
}

@article{arm,
  title={{ARM}: An {AutoRegressive} Large Multimodal Model with Unified Discrete Representations},
  author={Junke Wang and Xiao Wang and Jiacheng Pan and Xuefeng Hu and Feng Li and Jingxiang Sun and Chaorui Deng and Zilong Chen and Yunpeng Chen and Kaibin Tian and Matthew Gwilliam and Hao Chen and Danhui Guan and Kun Xu and Weilin Huang and Zuxuan Wu and Haoqi Fan and Yu-Gang Jiang and Zhenheng Yang},
  journal={arXiv preprint arXiv:2606.11188},
  year={2026},
  eprint={2606.11188},
  archivePrefix={arXiv},
  primaryClass={cs.CV},
  date={2026-06-09},
  url={https://arxiv.org/abs/2606.11188}
}

@article{braid,
  title = {{Bridging Interleaved Multi-Modal Reasoning as a Unified Decision Process}},
  author = {Hu, Zican and Hu, Xuyang and Liu, Yiming and Long, Zuwei and Liu, Wei and Hao, Yunzhuo and Gu, Jiawei and Li, Linjie and Cheng, Yu and Sun, Zhenhong and Gu, Weibo and Sun, Xing and Wang, Zhi},
  journal = {arXiv preprint arXiv:2607.03748},
  year = {2026},
  eprint = {2607.03748},
  archivePrefix = {arXiv},
  url = {https://arxiv.org/abs/2607.03748}
}

@article{chameleon,
  title={{Chameleon}: Mixed-Modal Early-Fusion Foundation Models},
  author={{Chameleon Team}},
  journal={arXiv preprint arXiv:2405.09818},
  year={2024},
  eprint={2405.09818},
  archivePrefix={arXiv},
  primaryClass={cs.CL},
  date={2024-05-16},
  url={https://arxiv.org/abs/2405.09818}
}

@article{danceopd,
  title={{DanceOPD: On-Policy Generative Field Distillation}},
  author={Zhou, Wei and Zhu, Xiongwei and Xu, Zelin and Dong, Bo and Gong, Lixue and Liang, Yongyuan and Chu, Meng and Qu, Leigang and Kong, Lingdong and Liu, Wei and Chua, Tat-Seng},
  journal={arXiv preprint arXiv:2606.27377},
  year={2026},
  url={https://arxiv.org/abs/2606.27377}
}

@inproceedings{dopds,
  title={{D-OPSD: On-Policy Self-Distillation for Continuously Tuning Step-Distilled Diffusion Models}},
  author={Jiang, Dengyang and Jin, Xin and Liu, Dongyang and Wang, Zanyi and Zheng, Mingzhe and Du, Ruoyi and Yang, Xiangpeng and Wu, Qilong and Li, Zhen and Gao, Peng and Yang, Harry and Hoi, Steven},
  year={2026},
  url={https://neurips.cc/virtual/2026/poster/153949},
  booktitle={Advances in Neural Information Processing Systems}
}

@inproceedings{gu2025thinkmorph,
  title={{ThinkMorph: Emergent Properties in Multimodal Interleaved Chain-of-Thought Reasoning}},
  author={Gu, Jiawei and Hao, Yunzhuo and Wang, Huichen and Li, Linjie and Shieh, Michael Qizhe and Choi, Yejin and Krishna, Ranjay and Cheng, Yu},
  year={2026},
  eprint={2510.27492},
  archiveprefix={arXiv},
  primaryclass={cs.CV},
  url={https://proceedings.iclr.cc/paper_files/paper/2026/hash/e5095602ad1c6a835e2b643ec4ed97d0-Abstract-Conference.html},
  booktitle={International Conference on Learning Representations},
  pages={141405--141447}
}

@inproceedings{hermesflow,
  title={{HermesFlow: Seamlessly Closing the Gap in Multimodal Understanding and Generation}},
  author={Yang, Ling and Zhang, Xinchen and Tian, Ye and Zhang, Shiyi and Shang, Chenming and Xu, Minghao and Zhang, Wentao and Cui, Bin},
  year={2025},
  eprint={2502.12148},
  archiveprefix={arXiv},
  url={https://proceedings.neurips.cc/paper_files/paper/2025/hash/59d4e18a60490b9ed9913f3be2b14839-Abstract-Conference.html},
  booktitle={Advances in Neural Information Processing Systems},
  pages={62248--62272},
  doi={10.52202/085713-2082},
  volume={38}
}

@inproceedings{huang2026alphagrpo,
  title={{AlphaGRPO}: Unlocking Self-Reflective Multimodal Generation in Unified Multimodal Models via Decompositional Verifiable Reward},
  author={Huang, Runhui and Wu, Jie and Yang, Rui and Liu, Zhe and Zhao, Hengshuang},
  year={2026},
  eprint={2605.12495},
  archiveprefix={arXiv},
  primaryclass={cs.CV},
  url={https://proceedings.mlr.press/v306/huang26bm.html},
  booktitle={Proceedings of the 43rd International Conference on Machine Learning},
  pages={47960--47982},
  volume={306},
  series={Proceedings of Machine Learning Research},
  publisher={PMLR}
}

@inproceedings{internalgap,
  title={{Turning Internal Gap into Self-Improvement: Promoting the Generation-Understanding Unification in MLLMs}},
  author={Han, Yujin and Chen, Hao and Han, Andi and Wang, Zhiheng and Liu, Xinyu and Zhang, Yingya and Zhang, Shiwei and Zou, Difan},
  year={2026},
  eprint={2507.16663},
  archiveprefix={arXiv},
  url={https://proceedings.iclr.cc/paper_files/paper/2026/hash/dceda5883d3223231bef121cc8da2d61-Abstract-Conference.html},
  booktitle={International Conference on Learning Representations},
  pages={136501--136534}
}

@inproceedings{jin2025srum,
  title={{SRUM: Fine-Grained Self-Rewarding for Unified Multimodal Models}},
  author={Jin, Weiyang and Niu, Yuwei and Liao, Jiaqi and Duan, Chengqi and Li, Aoxue and Gao, Shenghua and Liu, Xihui},
  year={2026},
  eprint={2510.12784},
  archiveprefix={arXiv},
  primaryclass={cs.CV},
  url={https://eccv.ecva.net/virtual/2026/poster/4190},
  booktitle={European Conference on Computer Vision}
}

@article{mild,
  title={{From Static to Dynamic: On-Policy Distillation from Image to Video Diffusion Models}},
  author={Jiang, Bingqing and Luo, Li and Yu, Zichao and Han, Yujin and Su, Zhaolong and Zou, Difan},
  journal={arXiv preprint arXiv:2609.34371},
  year={2026},
  url={https://arxiv.org/abs/2609.34371}
}

@inproceedings{pan2026gvu,
  title={{Learning to Generate via Understanding: Understanding-Driven Intrinsic Rewarding for Unified Multimodal Models}},
  author={Pan, Jiadong and Li, Liang and Peng, Yuxin and Tang, Yu-Ming and Wang, Shuohuan and Sun, Yu and Wu, Hua and Huang, Qingming and Wang, Haifeng},
  year={2026},
  eprint={2603.06043},
  archiveprefix={arXiv},
  primaryclass={cs.CV},
  url={https://openaccess.thecvf.com/content/CVPR2026/html/Pan_Learning_to_Generate_via_Understanding_Understanding-Driven_Intrinsic_Rewarding_for_Unified_CVPR_2026_paper.html},
  booktitle={Proceedings of the IEEE/CVF Conference on Computer Vision and Pattern Recognition},
  pages={22174--22184}
}

@inproceedings{self_forcing,
  title={{Self Forcing: Bridging the Train-Test Gap in Autoregressive Video Diffusion}},
  author={Huang, Xun and Li, Zhengqi and He, Guande and Zhou, Mingyuan and Shechtman, Eli},
  year={2025},
  url={https://proceedings.neurips.cc/paper_files/paper/2025/hash/f4823f831af67a3ef15e41a85434422a-Abstract-Conference.html},
  booktitle={Advances in Neural Information Processing Systems},
  pages={167283--167308},
  doi={10.52202/085713-5576},
  volume={38}
}

@article{selfthinker,
  title={{SelfThinker: Self-Evolving Reasoning via Reliability-Verified Intrinsic Visual Thoughts}},
  author={Chen, Zhangquan and Huang, Ruqi},
  journal={arXiv preprint arXiv:2610.40115},
  year={2026},
  url={https://arxiv.org/abs/2610.40115}
}

@article{stepopd,
  title={{STEP-OPD: Rethinking Output Targets and Internal Dynamics in On-Policy Distillation for Diffusion Models}},
  author={Wei, Qingyan and Li, Guangzhao and Tu, Xiaobing and Wang, Yinggui and Zhang, Xiantao and Ren, Jinkui and Liu, Xiaohong and Zhang, Linfeng},
  journal={arXiv preprint arXiv:2608.04887},
  year={2026},
  url={https://arxiv.org/abs/2608.04887}
}

@inproceedings{transfusion,
  title={{Transfusion}: Predict the Next Token and Diffuse Images with One Multi-Modal Model},
  author={Zhou, Chunting and Yu, Lili and Babu, Arun and Tirumala, Kushal and Yasunaga, Michihiro and Shamis, Leonid and Kahn, Jacob and Ma, Xuezhe and Zettlemoyer, Luke and Levy, Omer},
  booktitle={International Conference on Learning Representations},
  pages={6446--6469},
  year={2025},
  url={https://proceedings.iclr.cc/paper_files/paper/2025/hash/12678c3948153f4bc391f51e2082bd6e-Abstract-Conference.html}
}

@article{tuna2,
  title={{Tuna-2}: Pixel Embeddings Beat Vision Encoders for Multimodal Understanding and Generation},
  author={Zhiheng Liu and Weiming Ren and Xiaoke Huang and Shoufa Chen and Tianhong Li and Mengzhao Chen and Yatai Ji and Sen He and Jonas Schult and Belinda Zeng and Tao Xiang and Wenhu Chen and Ping Luo and Luke Zettlemoyer and Yuren Cong},
  journal={arXiv preprint arXiv:2604.24763},
  year={2026},
  eprint={2604.24763},
  archivePrefix={arXiv},
  primaryClass={cs.CV},
  date={2026-04-27},
  url={https://arxiv.org/abs/2604.24763}
}

@inproceedings{unicorn,
    title = "{U}ni{C}orn: Towards Self-Improving Unified Multimodal Models through Self-Generated Supervision",
    author = "Fang, Zhen  and
      Han, Ruiyan  and
      Sun, XinYu  and
      Ma, Yuchen  and
      Wang, Ziheng  and
      Zeng, Yu  and
      Chen, Zehui  and
      Chen, Lin  and
      Huang, Wenxuan  and
      Xu, Wei-Jie  and
      Cao, Yi  and
      Zhao, Feng",
    editor = "Liakata, Maria  and
      Moreira, Viviane P.  and
      Zhang, Jiajun  and
      Jurgens, David",
    booktitle = "Proceedings of the 64th Annual Meeting of the {A}ssociation for {C}omputational {L}inguistics (Volume 1: Long Papers)",
    month = jul,
    year = "2026",
    address = "San Diego, California, United States",
    publisher = "Association for Computational Linguistics",
    url = "https://aclanthology.org/2026.acl-long.621/",
    doi = "10.18653/v1/2026.acl-long.621",
    pages = "13638--13669",
    ISBN = "979-8-89176-390-6"
}

@inproceedings{unifiedgrpo,
  title={{Towards Unified Multimodal Interleaved Generation via Group Relative Policy Optimization}},
  author={Nie, Ming and Wang, Chunwei and Han, Jianhua and Xu, Hang and Zhang, Li},
  year={2025},
  eprint={2603.09538},
  archiveprefix={arXiv},
  url={https://proceedings.neurips.cc/paper_files/paper/2025/hash/0850848de2a37c65a055bf489ba63480-Abstract-Conference.html},
  booktitle={Advances in Neural Information Processing Systems},
  pages={5332--5353},
  doi={10.52202/085713-0189},
  volume={38}
}

@article{unirl,
  title = {{UniRL: Self-Improving Unified Multimodal Models via Supervised and Reinforcement Learning}},
  author = {Mao, Weijia and Yang, Zhenheng and Shou, Mike Zheng},
  journal = {arXiv preprint arXiv:2505.23380},
  year = {2025},
  eprint = {2505.23380},
  archivePrefix = {arXiv},
  url = {https://arxiv.org/abs/2505.23380}
}

@inproceedings{xie2025reca,
  title={{Reconstruction Alignment Improves Unified Multimodal Models}},
  author={Xie, Ji and Darrell, Trevor and Zettlemoyer, Luke and Wang, XuDong},
  year={2026},
  eprint={2509.07295},
  archiveprefix={arXiv},
  primaryclass={cs.CV},
  url={https://proceedings.iclr.cc/paper_files/paper/2026/hash/c34ddd05eb089991f06f3c5dc36836e0-Abstract-Conference.html},
  booktitle={International Conference on Learning Representations},
  pages={120095--120137}
}

@article{zheng2026uniedit,
  title = {{Uni-Edit: Intelligent Editing Is A General Task For Unified Model Tuning}},
  author = {Zheng, Dian and Zhang, Manyuan and Li, Hongyu and Liu, Hongbo and Zou, Kai and Feng, Kaituo and Li, Hongsheng},
  journal = {arXiv preprint arXiv:2605.21487},
  year = {2026},
  eprint = {2605.21487},
  archivePrefix = {arXiv},
  primaryClass = {cs.CV},
  doi = {10.48550/arXiv.2605.21487},
  url = {https://arxiv.org/abs/2605.21487}
}

@inproceedings{showo,
  title={{Show-o}: One Single Transformer to Unify Multimodal Understanding and Generation},
  author={Xie, Jinheng and Mao, Weijia and Bai, Zechen and Zhang, David Junhao and Wang, Weihao and Lin, Kevin Qinghong and Gu, Yuchao and Chen, Zhijie and Yang, Zhenheng and Shou, Mike Zheng},
  booktitle={International Conference on Learning Representations},
  pages={28240--28264},
  year={2025},
  url={https://proceedings.iclr.cc/paper_files/paper/2025/hash/45f0d179ef7e10eb7366550cd4e574ae-Abstract-Conference.html}
}

@article{unidisc,
  title={Unified Multimodal Discrete Diffusion},
  author={Swerdlow, Alexander and Prabhudesai, Mihir and Gandhi, Siddharth and Pathak, Deepak and Fragkiadaki, Katerina},
  journal={arXiv preprint arXiv:2503.20853},
  year={2025},
  eprint={2503.20853},
  archivePrefix={arXiv},
  primaryClass={cs.CV},
  date={2025-03-26},
  url={https://arxiv.org/abs/2503.20853}
}

@inproceedings{mmada,
  title={{MMaDA}: Multimodal Large Diffusion Language Models},
  author={Yang, Ling and Tian, Ye and Li, Bowen and Zhang, Xinchen and Shen, Ke and Tong, Yunhai and Wang, Mengdi},
  booktitle={Advances in Neural Information Processing Systems},
  pages={138867--138907},
  year={2025},
  url={https://proceedings.neurips.cc/paper_files/paper/2025/hash/caa934a507a952698d54efb24845fc4b-Abstract-Conference.html},
  volume={38},
  doi={10.52202/085713-4636}
}

@inproceedings{muddit,
  title={Beyond Text-to-Image: Liberating Generation with a Unified Discrete Diffusion Model},
  author={Shi, Qingyu and Bai, Jinbin and Zhao, Zhuoran and Chai, Wenhao and Yu, Kaidong and Wu, Jianzong and Song, Shuangyong and Tong, Yunhai and Li, Xiangtai and Li, Xuelong and Yan, Shuicheng},
  booktitle={International Conference on Learning Representations},
  pages={71124--71149},
  year={2026},
  url={https://proceedings.iclr.cc/paper_files/paper/2026/hash/73eebcdbc4e122eea5be2ca3823ffc26-Abstract-Conference.html}
}

@inproceedings{lavidao,
  title={{Lavida-O}: Elastic Large Masked Diffusion Models for Unified Multimodal Understanding and Generation},
  author={Li, Shufan and Gu, Jiuxiang and Liu, Kangning and Lin, Zhe and Wei, Zijun and Grover, Aditya and Kuen, Jason},
  booktitle={International Conference on Learning Representations},
  pages={50571--50603},
  year={2026},
  url={https://proceedings.iclr.cc/paper_files/paper/2026/hash/52d7e1f59be8a140bd5c3b0b5b8bdee2-Abstract-Conference.html}
}

@article{luminadimoo,
  title={{Lumina-DiMOO}: An Omni Diffusion Large Language Model for Multi-Modal Generation and Understanding},
  author={Xin, Yi and Qin, Qi and Luo, Siqi and Zhu, Kaiwen and Yan, Juncheng and Tai, Yan and Lei, Jiayi and Cao, Yuewen and Wang, Keqi and Wang, Yibin and Bai, Jinbin and Yu, Qian and Jiang, Dengyang and Pu, Yuandong and Chen, Haoxing and Zhuo, Le and He, Junjun and Luo, Gen and Li, Tianbin and Hu, Ming and Ye, Jin and Ye, Shenglong and Zhang, Bo and Xu, Chang and Wang, Wenhai and Li, Hongsheng and Zhai, Guangtao and Xue, Tianfan and Fu, Bin and Liu, Xiaohong and Qiao, Yu and Liu, Yihao},
  journal={arXiv preprint arXiv:2510.06308},
  year={2025},
  eprint={2510.06308},
  archivePrefix={arXiv},
  primaryClass={cs.CV},
  date={2025-10-07},
  url={https://arxiv.org/abs/2510.06308}
}

@article{unifork,
  title={{UniFork}: Exploring Modality Alignment for Unified Multimodal Understanding and Generation},
  author={Li, Teng and Lu, Quanfeng and Zhao, Lirui and Li, Hao and Zhu, Xizhou and Qiao, Yu and Zhang, Jun and Shao, Wenqi},
  journal={arXiv preprint arXiv:2506.17202},
  year={2025},
  eprint={2506.17202},
  archivePrefix={arXiv},
  primaryClass={cs.CV},
  date={2025-06-20},
  doi={10.48550/arXiv.2506.17202},
  url={https://arxiv.org/abs/2506.17202}
}

@inproceedings{vilau,
  title={{VILA-U}: a Unified Foundation Model Integrating Visual Understanding and Generation},
  author={Wu, Yecheng and Zhang, Zhuoyang and Chen, Junyu and Tang, Haotian and Li, Dacheng and Fang, Yunhao and Zhu, Ligeng and Xie, Enze and Yin, Hongxu and Yi, Li and Han, Song and Lu, Yao},
  booktitle={International Conference on Learning Representations},
  pages={93620--93638},
  year={2025},
  url={https://proceedings.iclr.cc/paper_files/paper/2025/hash/e9e140df6de01afb672cb859d203c307-Abstract-Conference.html}
}

@inproceedings{janus,
  title={{Janus}: Decoupling Visual Encoding for Unified Multimodal Understanding and Generation},
  author={Wu, Chengyue and Chen, Xiaokang and Wu, Zhiyu and Ma, Yiyang and Liu, Xingchao and Pan, Zizheng and Liu, Wen and Xie, Zhenda and Yu, Xingkai and Ruan, Chong and Luo, Ping},
  booktitle={Proceedings of the IEEE/CVF Conference on Computer Vision and Pattern Recognition (CVPR)},
  month=jun,
  year={2025},
  pages={12966--12977},
  eprint={2410.13848},
  archivePrefix={arXiv},
  primaryClass={cs.CV},
  url={https://openaccess.thecvf.com/content/CVPR2025/html/Wu_Janus_Decoupling_Visual_Encoding_for_Unified_Multimodal_Understanding_and_Generation_CVPR_2025_paper.html}
}

@inproceedings{metamorph,
  title={{MetaMorph}: Multimodal Understanding and Generation via Instruction Tuning},
  author={Shengbang Tong and David Fan and Jiachen Li and Yunyang Xiong and Xinlei Chen and Koustuv Sinha and Michael Rabbat and Yann LeCun and Saining Xie and Zhuang Liu},
  booktitle={Proceedings of the IEEE/CVF International Conference on Computer Vision},
  pages={17001--17012},
  year={2025},
  url={https://openaccess.thecvf.com/content/ICCV2025/html/Tong_MetaMorph_Multimodal_Understanding_and_Generation_via_Instruction_Tuning_ICCV_2025_paper.html}
}

@article{metaqueries,
  title={Transfer between Modalities with {MetaQueries}},
  author={Xichen Pan and Satya Narayan Shukla and Aashu Singh and Zhuokai Zhao and Shlok Kumar Mishra and Jialiang Wang and Zhiyang Xu and Jiuhai Chen and Kunpeng Li and Felix Juefei-Xu and Ji Hou and Saining Xie},
  journal={arXiv preprint arXiv:2504.06256},
  year={2025},
  eprint={2504.06256},
  archivePrefix={arXiv},
  primaryClass={cs.CV},
  url={https://arxiv.org/abs/2504.06256}
}

@article{blip3o,
  title={{BLIP3-o}: A Family of Fully Open Unified Multimodal Models---Architecture, Training and Dataset},
  author={Jiuhai Chen and Zhiyang Xu and Xichen Pan and Yushi Hu and Can Qin and Tom Goldstein and Lifu Huang and Tianyi Zhou and Saining Xie and Silvio Savarese and Le Xue and Caiming Xiong and Ran Xu},
  journal={arXiv preprint arXiv:2505.09568},
  year={2025},
  eprint={2505.09568},
  archivePrefix={arXiv},
  primaryClass={cs.CV},
  url={https://arxiv.org/abs/2505.09568}
}

@article{mogao,
  title={{Mogao}: An Omni Foundation Model for Interleaved Multi-Modal Generation},
  author={Chao Liao and Liyang Liu and Xun Wang and Zhengxiong Luo and Xinyu Zhang and Wenliang Zhao and Jie Wu and Liang Li and Zhi Tian and Weilin Huang},
  journal={arXiv preprint arXiv:2505.05472},
  year={2025},
  eprint={2505.05472},
  archivePrefix={arXiv},
  primaryClass={cs.CV},
  url={https://arxiv.org/abs/2505.05472}
}

@article{rxbrain,
  title={{RxBrain}: Embodied Cognition Foundation Model with Joint Language-Visual Reasoning and Imagination},
  author={Liang, Haotian and Chen, Mingkang and Huang, Yufei and Guo, Yuchun and Zhu, Xiaomeng and Shi, Xiangli and Wang, Kaixuan and Mao, Yunxuan and Zhou, Weijie and Chen, Ling and Zeng, Shirong and Long, Yueyu and Si, Yuchen and Zhu, Yajuan and Zhou, Xingyu and Wang, Minghui and He, Wanjia and Yang, Xin and Xiang, Lingzhu and Liu, Zhiqing and Ma, Bohan and Huang, Xiran and Yang, Tianshuo and Liu, Zhiheng and Xiong, Xuantang and Lu, Zisheng and Luo, Ping and Mu, Yao and Hu, Han and Zhang, Zhengyou},
  journal={arXiv preprint arXiv:2607.14187},
  year={2026},
  eprint={2607.14187},
  archivePrefix={arXiv},
  primaryClass={cs.AI},
  date={2026-07-15},
  doi={10.48550/arXiv.2607.14187},
  url={https://arxiv.org/abs/2607.14187}
}

@inproceedings{geneval,
  title={{GenEval}: An Object-Focused Framework for Evaluating Text-to-Image Alignment},
  author={Ghosh, Dhruba and Hajishirzi, Hannaneh and Schmidt, Ludwig},
  booktitle={Advances in Neural Information Processing Systems},
  volume={36},
  year={2023},
  url={https://proceedings.neurips.cc/paper_files/paper/2023/hash/a3bf71c7c63f0c3bcb7ff67c67b1e7b1-Abstract-Datasets_and_Benchmarks.html},
  pages={52132--52152}
}

@article{dpgbench,
  title = {{ELLA}: Equip Diffusion Models with {LLM} for Enhanced Semantic Alignment},
  author = {Hu, Xiwei and Wang, Rui and Fang, Yixiao and Fu, Bin and Cheng, Pei and Yu, Gang},
  journal = {arXiv preprint arXiv:2403.05135},
  year = {2024},
  url = {https://arxiv.org/abs/2403.05135}
}

@article{longtextbench,
  title = {{X-Omni}: Reinforcement Learning Makes Discrete Autoregressive Image Generative Models Great Again},
  author = {Geng, Zigang and Wang, Yibing and Ma, Yeyao and Li, Chen and Rao, Yongming and Gu, Shuyang and Zhong, Zhao and Lu, Qinglin and Hu, Han and Zhang, Xiaosong and {Linus} and Wang, Di and Jiang, Jie},
  journal = {arXiv preprint arXiv:2507.22058},
  year = {2025},
  url = {https://arxiv.org/abs/2507.22058}
}

@article{geditbench,
  title = {{Step1X-Edit}: A Practical Framework for General Image Editing},
  author = {Liu, Shiyu and Han, Yucheng and Xing, Peng and Yin, Fukun and Wang, Rui and Cheng, Wei and Liao, Jiaqi and Wang, Yingming and Fu, Honghao and Han, Chunrui and Li, Guopeng and Peng, Yuang and Sun, Quan and Wu, Jingwei and Cai, Yan and Ge, Zheng and Ming, Ranchen and Xia, Lei and Zeng, Xianfang and Zhu, Yibo and Jiao, Binxing and Zhang, Xiangyu and Yu, Gang and Jiang, Daxin},
  journal = {arXiv preprint arXiv:2504.17761},
  year = {2025},
  url = {https://arxiv.org/abs/2504.17761}
}

@inproceedings{pixartalpha,
  title={{PixArt-$\alpha$}: Fast Training of Diffusion Transformer for Photorealistic Text-to-Image Synthesis},
  author={Chen, Junsong and Yu, Jincheng and Ge, Chongjian and Yao, Lewei and Xie, Enze and Wang, Zhongdao and Kwok, James and Luo, Ping and Lu, Huchuan and Li, Zhenguo},
  booktitle={International Conference on Learning Representations},
  year={2024},
  url={https://proceedings.iclr.cc/paper_files/paper/2024/hash/fe989bb038b5dcc44181255dd6913e43-Abstract-Conference.html},
  pages={57611--57640}
}

@inproceedings{oasis,
  title     = {{Oasis}: One Image is All You Need for Multimodal Instruction Data Synthesis},
  author    = {Zhang, Letian and Cui, Quan and Zhao, Bingchen and Yang, Cheng},
  booktitle = {Proceedings of the IEEE/CVF International Conference on Computer Vision (ICCV)},
  pages     = {3542--3551},
  year      = {2025},
  url       = {https://openaccess.thecvf.com/content/ICCV2025/html/Zhang_Oasis_One_Image_is_All_You_Need_for_Multimodal_Instruction_ICCV_2025_paper.html}
}

@inproceedings{grape,
  title     = {The Best Instruction-Tuning Data are Those That Fit},
  author    = {Zhang, Dylan and Dai, Qirun and Peng, Hao},
  booktitle = {Advances in Neural Information Processing Systems},
  volume    = {38},
  pages     = {141172--141208},
  year      = {2025},
  doi       = {10.52202/085713-4717},
  url       = {https://proceedings.neurips.cc/paper_files/paper/2025/hash/cea04322465ad2f261f08e5b47ba9e7a-Abstract-Conference.html}
}

@inproceedings{tessy,
  title     = {How to Fine-Tune a Reasoning Model? {A} Teacher--Student Cooperation Framework to Synthesize Student-Consistent {SFT} Data},
  author    = {Huang, Zixian and Yang, Kaichen and Huang, Xu and Hao, Feiyang
               and Ge, Qiming and Li, Bowen and Du, He and Chen, Kai and Guo, Qipeng},
  booktitle = {Proceedings of the 43rd International Conference on Machine Learning},
  series    = {Proceedings of Machine Learning Research},
  volume    = {306},
  pages     = {48072--48092},
  publisher = {PMLR},
  year      = {2026},
  url       = {https://proceedings.mlr.press/v306/huang26bq.html}
}
}
\clearpage
\appendix
\crefalias{section}{appendix}
\crefalias{subsection}{subappendix}
\crefalias{subsubsection}{subsubappendix}
\section{Training Data Construction}
\label{sec:data_construction}

\paragraph{Understanding data.}
We construct 57,600 image-question pairs from FineVision~\cite{finevision_data} (38,400) and LLaVA-OneVision-1.5-Instruct-Data~\cite{llava_ov15_data} (19,200). The mixture emphasizes charts, diagrams, structured documents, mathematics, and spatial relations, complemented by general visual question answering and text recognition. We randomly sample candidates from each subcategory, check input validity and context limits, and exclude known evaluation-image overlaps. We deduplicate images and retain one question per image.

\paragraph{Generation data.}
For generation, we target 50,000 text--image pairs from BLIP3o-60k~\cite{blip3o}, allocating equal quotas to its 11 subsets. We read records in their original order, check prompt and image availability, and deduplicate images. Subsets with fewer eligible examples contribute only those available, and unused quotas are not redistributed. The resulting 38,239 pairs cover general image generation, compositional prompts, and text rendering.

\paragraph{Editing data.}
For editing, we target 25,000 source-image, instruction, and target-image triplets from OmniEdit-Filtered-1.2M~\cite{omniedit_data}, using the same cap for each data file. We process files and their records in a fixed order, taking up to the cap from each file and stopping once the total target is reached. Files with fewer eligible examples contribute only those available. The resulting pool primarily covers object replacement, attribute modification, addition, and removal, with additional environment and style edits.

\paragraph{SFT target construction.}
For Reference-SFT, understanding labels are the answers provided by the source datasets, while generation and editing labels are their paired target images. For Teacher-SFT, we generate answers and output images before training through rollouts of the corresponding task teachers on the same inputs: image--question pairs for understanding, text prompts for generation, and source images with editing instructions for editing. These outputs serve as fixed SFT targets. Teacher rollout settings are detailed in \cref{sec:distillation_controls}.

\section{Training and Distillation Details}
\label{sec:implementation}

We first specify the shared training setup, then follow an IRIS-OPD update from student sampling to teacher queries and loss aggregation. The final subsection details the comparison methods.

\subsection{Training Configuration}
\label{sec:training_configuration}

\paragraph{Trainable components.}
For the BAGEL student, only the VAE codec and the fixed 2D sinusoidal positional embeddings remain frozen. All other student parameters are fully fine-tuned.

\paragraph{Batch composition.}
Joint runs use the batch composition in \cref{sec:experimental_setup}. For task-specific training, understanding-only runs use only understanding data, while generation-and-editing runs use only generation and editing data. The per-task batch sizes remain the same as in joint training: 96 understanding examples or 48 generation and 48 editing examples per step. With the same 800 optimization steps, the total number of training examples processed for each included task is also unchanged.

\paragraph{Optimization and checkpointing.}
All post-training variants follow the optimization settings in \cref{tab:training_settings}. Gradients are accumulated across the active task batches and globally clipped before each AdamW update. The exponential moving average (EMA) is updated after every optimizer step, and all post-trained models are evaluated using the final EMA checkpoint.

\paragraph{Numerical precision.}
Student forward computation uses bfloat16 (BF16), while master parameters, optimizer states, and gradient reduction use 32-bit floating point (FP32).

\paragraph{Teacher inference.}
All teacher models remain frozen throughout training. For IRIS-OPD, the 16 teacher-inference GPUs host six understanding replicas with two GPUs each, two generation replicas with one GPU each, and two editing replicas with one GPU each.

\subsection{Student Sampling}
\label{sec:student_sampling}

At each optimization step, we generate rollouts from the current student under the task conditions, keeping its parameters fixed during sampling. The resulting text prefixes and sampled image states are used for subsequent teacher queries and distillation. The updated student then generates fresh rollouts for the next optimization step.

\paragraph{Autoregressive sampling.}
For autoregressive decoding, let $\ell_{rj}(v)$ denote the current student's logit for token $v$, conditioned on $c_r$ and the generated prefix $h_{rj}=y_{r,<j}$. At temperature $T>0$, we perform multinomial sampling using
\begin{equation*}
\begin{aligned}
\pi_{rj}^{(T)}(v)
&=\frac{\exp(\ell_{rj}(v)/T)}
{\sum_{u\in\mathcal V}\exp(\ell_{rj}(u)/T)},\\
y_{rj}&\sim\operatorname{Categorical}\!\left(\pi_{rj}^{(T)}\right),
\end{aligned}
\end{equation*}
where $\mathcal V$ denotes the output vocabulary. Sampling stops when an end-of-sequence (EOS) token is generated or the response reaches $L_{\mathrm{resp}}$ tokens. The packed-context length is limited to $L_{\mathrm{ctx}}$.

In our experiments, we set $T=1.0$, disable top-$k$ filtering, and set top-$p$ to 1.0. The length limits are $L_{\mathrm{resp}}=8{,}192$ and $L_{\mathrm{ctx}}=16{,}384$ tokens.

\paragraph{Flow-based sampling.}
For a grid with $N\geq1$ intervals and time-shift factor $\rho>0$, the flow times are
\begin{equation}
a_i=1-\frac{i}{N},\qquad
\sigma_i=\frac{\rho a_i}{1+(\rho-1)a_i},
\qquad i=0,\ldots,N.
\end{equation}
We sample the query time by drawing a grid index independently of the initial noise:
\begin{equation*}
K\sim\operatorname{Uniform}\{0,\ldots,N-1\},
\qquad \sigma_{\mathrm q}=\sigma_K.
\end{equation*}
This assigns equal probability to the first $N$ grid nodes, including the initial noise state $\sigma_0=1$ and excluding the final clean state $\sigma_N=0$.

Let $\bar\theta$ denote the student parameters held fixed during rollout collection. At the same target state and flow time, let $v_c$ denote the fully conditioned student velocity, and let $v_t^-$ and $v_I^-$ denote the velocities with the text prompt or source-image condition removed, respectively. For text and image guidance scales $g_t,g_I\geq1$, BAGEL's native classifier-free guidance (CFG) convention combines these predictions sequentially and applies global norm rescaling:
\begin{equation*}
\begin{aligned}
u_t &= v_t^-+g_t(v_c-v_t^-),\\
u &= v_I^-+g_I(u_t-v_I^-),\\
\alpha &= \operatorname{clip}\!\left(
\frac{\|v_c\|_2}{\|u\|_2+\epsilon},\alpha_{\min},1\right),\\
v_{\bar\theta}^{\mathrm{CFG}}
&=\begin{cases}
\alpha u, & g_t>1,\\
v_c, & g_t=1.
\end{cases}
\end{aligned}
\end{equation*}
Here $\alpha_{\min}\in[0,1]$ bounds the rescaling factor and $\epsilon>0$ stabilizes the norm ratio. The norms are computed over all target-latent coordinates. When $g_I=1$, the image-guidance combination reduces to $u=u_t$; when $g_t=1$, the native implementation directly uses $v_c$ without guidance mixing or rescaling.

Starting from $z_0\sim\mathcal N(0,I)$ at time $\sigma_0$, we apply $K$ Euler updates:
\begin{equation}
z_{i+1}=z_i+(\sigma_{i+1}-\sigma_i)
v_{\bar\theta}^{\mathrm{CFG}}(z_i,\sigma_i,c_\tau),
\label{eq:student_flow_step}
\end{equation}
for $i=0,\ldots,K-1$. The resulting $(z_K,\sigma_K,c_\tau)$ is the state used for teacher querying and distillation.

In our experiments, we set $N=25$, $\rho=3$, $g_t=g_I=1$, $\alpha_{\min}=0$, and $\epsilon=10^{-8}$. Unit guidance bypasses CFG mixing and normalization, so rollouts use $v_c$ directly. 

\subsection{Teacher Interface Alignment}
\label{sec:teacher_alignment}

Given the student states, we query each teacher through its native interface and express its predictions in the student's output space. Image conditions follow model-specific preprocessing, while the response prefixes and target image states remain those sampled by the student.

\paragraph{Input preprocessing.}
\Cref{tab:input_preprocessing} summarizes the student's ViT and VAE preprocessing settings. Understanding images and editing source images use task-specific ViT transforms, while generation and editing use dynamic image geometry in the VAE pathway. For editing, the student's source-image latents remain clean and are assigned flow time zero.

\begin{table}[!ht]
\centering
\captionsetup{position=top,skip=4pt}
\caption{Student input preprocessing. Edge lengths are in pixels, listed as minimum / maximum.}
\label{tab:input_preprocessing}
\paperTableStyle
\renewcommand{\arraystretch}{1.12}
\scaleTableToWidth{\columnwidth}{%
\begin{tabular}{@{}lccc@{}}
\toprule
\textbf{Task} & \textbf{Image pathway} & \textbf{Stride} & \textbf{Min. / max. edge} \\
\midrule
Understanding & ViT & 14 & 378 / 980 \\
Generation and editing & VAE & 16 & 512 / 1024 \\
Editing & ViT & 14 & 224 / 518 \\
\bottomrule
\end{tabular}%
}
\end{table}

\paragraph{Autoregressive alignment.}
The understanding teacher constructs its image-question context with its native visual processor and chat template, then appends the response token IDs sampled by the student. Causal next-token predictions are aligned by response position and vocabulary index, giving the teacher distributions in \cref{eq:token_predictions}. In our experiments, BAGEL and Qwen2.5-VL-72B-Instruct share the same response tokenizer, and both prediction heads have 152,064 output dimensions. 

\paragraph{Flow-based alignment.}
Flow-based queries preserve the sampled target state in BAGEL's VAE coordinate system, defined by the clean-image encoding
\begin{equation}
z_{\mathrm{clean}}=s_{\mathrm{VAE}}\bigl(\mu_{\mathrm{VAE}}(I)-b_{\mathrm{VAE}}\bigr).
\end{equation}
Here $\mu_{\mathrm{VAE}}(I)$ is the VAE posterior mean, and $s_{\mathrm{VAE}}$ and $b_{\mathrm{VAE}}$ are the scale and shift. Let $\mathcal P_\tau$, for $\tau\in\{G,E\}$, denote the reshape and coordinate permutation that converts BAGEL's packed latent into the assigned teacher's native layout. Its inverse returns the predicted field to the student's layout. This conversion preserves the target image geometry and latent coordinates, so both flow teachers are queried at the student's sampled resolution. The remaining mappings concern the teacher's time and velocity conventions, as detailed below.

In our implementation, BAGEL and both flow teachers use the same normalization constants, $s_{\mathrm{VAE}}=0.3611$ and $b_{\mathrm{VAE}}=0.1159$, with 16 latent channels and spatial downsampling by a factor of 8. BAGEL packs $2\times2$ latent patches into 64-dimensional tokens, giving $(H/16)(W/16)$ tokens for an image of size $H\times W$.

\paragraph{Generation teacher.}
For Z-Image, $\mathcal P_G$ unpacks the student tokens into a spatial latent, and the native query time is $1-\sigma$. Let $f_{\mathrm{cond}}$ and $f_{\mathrm{uncond}}$ denote its predictions at this same state, conditioned on the generation prompt and an empty negative prompt, respectively. With guidance coefficient $\gamma_G$, the aligned target is
\begin{equation}
\widetilde v_G
=-\mathcal P_G^{-1}\!\left[
f_{\mathrm{cond}}+\gamma_G(f_{\mathrm{cond}}-f_{\mathrm{uncond}})
\right].
\label{eq:zimage_guidance}
\end{equation}
The minus sign converts the teacher's prediction to BAGEL's velocity convention. Both branches evaluate the selected student state directly. In our experiments, we set $\gamma_G=4$ and use Z-Image's native prompt encoding with a 512-token limit.

\paragraph{Editing teacher.}
For FLUX.1 Kontext [dev], $\mathcal P_E$ reorders the coordinates within each packed patch, and the native query time is $\sigma$. The teacher concatenates the converted target tokens with clean source-image latents and predicts with guidance embedding $\gamma_E$. Let $f_{E,\mathrm{tgt}}$ denote the target portion of this prediction. The aligned velocity is
\begin{equation*}
\widetilde v_E=\mathcal P_E^{-1}\!\left(f_{E,\mathrm{tgt}}\right).
\end{equation*}
The source latents supply a fixed condition; only the target prediction enters distillation. The teacher resizes the original source image to the native resolution bucket closest to its aspect ratio and encodes it using the VAE posterior mode. This source resolution is chosen independently of the target state.

In our experiments, Kontext uses its 17 native resolution buckets of approximately one megapixel, including $1024\times1024$, $1248\times832$, and $1568\times672$, and we set $\gamma_E=2.5$. Its T5 branch uses a 512-token limit, while the CLIP branch follows the native 77-token limit with truncation when needed.

\subsection{Loss Aggregation}
\label{sec:loss_aggregation}

We aggregate discrepancies across the full optimization batch, over sampled response tokens for understanding and valid target-latent coordinates for generation and editing.

\paragraph{Autoregressive loss.}
For each understanding record $r$, let $n_r$ be its sampled response length, including an EOS only when one was actually generated. With $N_U=\sum_{r\in\mathcal B_U}n_r$, the token-averaged loss is
\begin{equation}
\mathcal L_U=\frac{1}{N_U}\sum_{r\in\mathcal B_U}
\sum_{j=1}^{n_r}D_{\mathrm{JS}}(p_{rj},q_{rj}).
\end{equation}
Each full-vocabulary JSD term uses temperature 1. The image and question provide context and are not themselves response-loss positions.

\paragraph{Flow-based loss.}
We jointly average generation and editing errors over all valid target-latent coordinates. Let $P_r$ be the number of valid target-latent patches in visual record $r$, $d=64$ the scalar dimension of a packed patch, and $N_P=\sum_{r\in\mathcal B_G\cup\mathcal B_E}P_r$. Writing the student and aligned teacher predictions for patch $p$ as $v_{\theta,rp}$ and $\widetilde v_{T_{\tau_r},rp}$, respectively, gives
\begin{equation}
\mathcal L_V=\frac{1}{dN_P}
\sum_{r\in\mathcal B_G\cup\mathcal B_E}\sum_{p=1}^{P_r}
\left\|v_{\theta,rp}-\widetilde v_{T_{\tau_r},rp}\right\|_2^2.
\end{equation}
Thus $N_V=dN_P$ in \cref{eq:visual_loss}. 

\paragraph{Joint optimization.}
The two losses enter \cref{eq:joint_opd} with the coefficients given in \cref{sec:experimental_setup}. Within each objective, each record's mean loss is weighted in proportion to its number of response tokens or valid target-latent coordinates, respectively. The loss coefficients remain fixed throughout training, and gradient clipping is applied once to the combined gradients as described in \cref{sec:training_configuration}.


\subsection{Supervision and State-Source Controls}
\label{sec:distillation_controls}

The KD controls retain IRIS-OPD's teachers and prediction-matching objectives while varying the source of the queried states. The SFT baselines instead fit fixed answer and image targets.

\paragraph{Student-KD.}
Student-KD uses cached rollouts from the frozen initial student for the prescribed training draws, with the sampling settings in \cref{sec:student_sampling}. Its sampling model stays fixed, while IRIS-OPD refreshes the sampling model at every update.

\paragraph{Teacher-KD and Reference-KD.}
Teacher-KD uses the same precomputed answers and images as Teacher-SFT, whose rollout and image-resizing settings are detailed below.
For understanding, the context is extended with a fixed teacher-generated answer in Teacher-KD or a dataset reference answer in Reference-KD. For generation and editing, the corresponding teacher-generated or dataset target image is encoded with the student VAE and converted into a queried state using
\begin{equation}
z_{\sigma_i}=(1-\sigma_i)z_{\mathrm{endpoint}}
+\sigma_i\xi.
\label{eq:endpoint_states}
\end{equation}
Here $\xi\sim\mathcal N(0,I)$ and $i\sim\operatorname{Uniform}\{0,\ldots,N-1\}$ are sampled independently, with $\sigma_i$ taken from the flow-time grid in \cref{sec:student_sampling}. The assigned teachers are queried at these states, and their token distributions or velocities provide the distillation targets.

\paragraph{Reference-SFT.}
Reference-SFT uses the dataset-provided answers and target images described in \cref{sec:data_construction}.

\paragraph{Teacher-SFT.}
We generate teacher answers and images before training, with one output per input. For understanding, we use Qwen2.5-VL-72B-Instruct with greedy decoding (temperature 0), a repetition penalty of 1.05, a maximum response length of 8,192 tokens, and a total context limit of 16,384 tokens.

For generation, Z-Image produces $1024\times1024$ images using 50 sampling steps, CFG with coefficient 4, an empty negative prompt, and no CFG norm rescaling. The prompt-encoding limit is 512 tokens.

For editing, FLUX.1 Kontext [dev] uses 28 sampling steps and a guidance embedding of 2.5. The source image follows the teacher's native resizing, while the output resolution is selected from the native buckets according to the corresponding training target's aspect ratio. Edited outputs are resized with bicubic interpolation to the training target dimensions when needed. The T5 and CLIP branches use their native limits of 512 and 77 tokens, respectively. Image rollouts use deterministic seeds derived from the input record identifiers.

During student training, both SFT baselines use cross-entropy for understanding and flow matching for generation and editing; image flow times are sampled from the grid in \cref{sec:student_sampling}.

\section{Evaluation Protocol}
\label{sec:evaluation_protocol}

We specify the benchmark instances and inference settings, then explain how predictions are scored and combined into the results reported in the main text.

\subsection{Evaluation Suite}
\label{sec:evaluation_suite}

\paragraph{Evaluation groups.}
All BAGEL variants use the same benchmark records, prompts, and scoring procedures. Post-trained variants use the checkpoints specified in \cref{sec:training_configuration}. The suite contains 22 benchmarks, grouped by task and by general or reasoning capability in \cref{tab:evaluation_groups}.

\begin{table}[!ht]
\centering
\captionsetup{position=top,skip=4pt}
\caption{The 22 evaluation benchmarks, grouped by task and capability.}
\label{tab:evaluation_groups}
\paperTableStyle
\fontsize{9}{10.8}\selectfont
\setlength{\tabcolsep}{3pt}
\begin{tabular}{@{}
    >{\raggedright\arraybackslash}p{0.23\columnwidth}
    >{\raggedright\arraybackslash}p{\dimexpr0.385\columnwidth-6pt\relax}
    >{\raggedright\arraybackslash}p{\dimexpr0.385\columnwidth-6pt\relax}
@{}}
\toprule
\textbf{Task} & \textbf{General} & \textbf{Reasoning} \\
\midrule
Understanding
& \mbox{MMBench}, \mbox{MMStar}, \mbox{SEED-Bench}, \mbox{MM-Vet}, \mbox{MM-Vet v2}, \mbox{OCRBench}, \mbox{BLINK}
& \mbox{MMMU}, \mbox{MMMU-Pro}, \mbox{MATH-Vision}, \mbox{MathVerse}, \mbox{VisuLogic} \\
\addlinespace[3pt]
Generation
& \mbox{GenEval}, \mbox{GenEval 2}, \mbox{DPG-Bench}, \mbox{LongText-Bench}
& \mbox{WISE-Verified}, \mbox{T2I-ReasonBench} \\
\addlinespace[3pt]
Editing
& \mbox{GEdit-Bench}, \mbox{ImgEdit}
& \mbox{KRIS-Bench}, \mbox{RISE} \\
\bottomrule
\end{tabular}
\end{table}

\paragraph{Benchmark instances.}
MMBench uses the English development split of V1 (20230712). We use the image-only subset of SEED-Bench, the validation splits of MMMU and BLINK, the full test set of MATH-Vision, and the MINI split of MathVerse. MATH-Vision and BLINK use the released reference-answer corrections. GenEval uses rewritten prompts, and GEdit-Bench uses its English subset. For WISE, we use the verified version, WISE-Verified, released in the official repository.\footnote{\url{https://github.com/PKU-YuanGroup/WISE}}

\subsection{BAGEL Inference}
\label{sec:evaluation_inference}

We use the inference procedures released with BAGEL~\cite{bagel}. For each benchmark, BAGEL and all post-trained variants use the same decoding and sampling settings.

\paragraph{Autoregressive inference.}
Understanding uses BAGEL's native multimodal chat interface and greedy decoding. Each benchmark follows its evaluation prompt template, with chain-of-thought (CoT) prompting and response limits specified in \cref{tab:evaluation_understanding}. MMMU-Pro evaluates both the 10-choice Standard setting and the Vision setting.

\begin{table}[!t]
\centering
\captionsetup{position=top,skip=4pt}
\caption{Understanding inference settings for all BAGEL variants. Decoding is greedy. MMMU-Pro includes the 10-choice Standard and Vision settings; CoT denotes chain-of-thought prompting.}
\label{tab:evaluation_understanding}
\paperTableStyle
\fontsize{9}{10.8}\selectfont
\setlength{\tabcolsep}{3pt}
\scaleTableToWidth{\columnwidth}{%
\begin{tabular}{@{}lcc@{}}
\toprule[0.9pt]
\textbf{Benchmark} & \textbf{Max. new tokens} & \textbf{Prompt} \\
\midrule
MMMU & 16,384 & CoT \\
MMMU-Pro & 2,048 & CoT \\
VisuLogic & 8,192 & CoT \\
Other benchmarks & 2,048 & Benchmark default \\
\bottomrule[0.9pt]
\end{tabular}%
}
\end{table}

\paragraph{Flow-based image sampling.}
We use BAGEL's native Euler sampler and classifier-free guidance. Generation uses global norm rescaling; editing rescales each latent patch's text-guided prediction across channels before applying image guidance. Evaluation uses 50 time nodes with shift 3, yielding 49 Euler updates. \Cref{tab:evaluation_settings} gives the guidance scales, active intervals, and number of outputs per input. A restricted interval applies to both text and image guidance.

Text-to-image evaluations use $1024\times1024$ outputs. Editing follows the source image's aspect ratio under native resizing, with minimum and maximum edge settings of 512 and 1024 pixels and 16-pixel alignment. For multi-image KRIS-Bench inputs, all source images are retained in their original order, and the first determines the output dimensions. For each benchmark, sampling starts from seed 42 and increments the seed once per output in benchmark order.

\begin{table}[!t]
\centering
\captionsetup{position=top,skip=4pt}
\caption{Image inference settings for all BAGEL variants. The text-guidance scale is 4 when guidance is active. Intervals refer to $\sigma$; All covers the full trajectory. Dashes indicate that image guidance does not apply. LongText-Bench uses the same settings for EN and ZH.}
\label{tab:evaluation_settings}
\paperTableStyle
\fontsize{9}{10.8}\selectfont
\setlength{\tabcolsep}{3pt}
\scaleTableToWidth{\columnwidth}{%
\begin{tabular}{@{}lccc@{}}
\toprule[0.9pt]
\textbf{Benchmark} & \textbf{\benchhead{Image\\guidance}} & \textbf{\benchhead{Guidance\\interval}} & \textbf{\benchhead{Images per\\record}} \\
\midrule
\multicolumn{4}{@{}l}{\traininggroup{Standard inference}} \\[-1pt]
GenEval & --- & All & 4 \\
GenEval 2 & --- & All & 1 \\
DPG-Bench & --- & All & 4 \\
LongText-Bench & --- & All & 4 \\
ImgEdit & 1.5 & All & 1 \\
GEdit-Bench & 1.5 & $(0.4,1]$ & 1 \\
\addlinespace[3pt]
\multicolumn{4}{@{}l}{\traininggroup{With thinking}} \\[-1pt]
WISE-Verified & --- & $(0.4,1]$ & 1 \\
T2I-ReasonBench & --- & $(0.4,1]$ & 1 \\
KRIS-Bench & 1.5 & All & 1 \\
RISE & 2 & All & 1 \\
\bottomrule[0.9pt]
\end{tabular}%
}
\end{table}

\paragraph{Thinking-enabled inference.}
WISE-Verified and T2I-ReasonBench use BAGEL's WISE inference procedure, while KRIS-Bench and RISE use its thinking-enabled editing procedures. Each variant first generates a text reasoning sequence at temperature 0.3 with a 2,048-token limit, then retains it as context for image generation or editing.

\subsection{Inference for External Models}
\label{sec:reference_inference}

External models use the same benchmark records and scoring procedures while retaining their native inference interfaces.

\paragraph{Understanding models.}
Qwen2.5-VL-7B-Instruct and Qwen2.5-VL-72B-Instruct use their native chat templates with vLLM, and greedy decoding. Response budgets follow \cref{tab:evaluation_understanding}. 

\paragraph{Generation and editing models.}
Z-Image uses 50 sampling steps, guidance 4 without norm rescaling, an empty negative prompt, and $1024\times1024$ outputs. FLUX.1 Kontext [dev] uses 28 steps and a guidance embedding of 2.5; its source and output dimensions follow the native resolution bucket closest to the source aspect ratio. Both models use a 512-token prompt-encoding limit, with Kontext's CLIP branch retaining its native 77-token limit.

\subsection{Scoring and Aggregation}
\label{sec:evaluation_aggregation}

We first compute scores using each benchmark's evaluation protocol, then combine benchmark settings and summarize relative gains over BAGEL.

\paragraph{Understanding scores.}
MMBench reports circular accuracy, and BLINK reports the mean accuracy over its 14 subtasks. MM-Vet and MM-Vet v2 use GPT-4o with their benchmark-specific grading prompts, averaging five grading runs. MathVerse uses GPT-4o for answer extraction and correctness judgment. OCRBench uses normalized answer matching and retains its native total score; MMMU open-ended questions use the benchmark's answer parser and matching rules.

\paragraph{Generation and editing scores.}
\Cref{tab:evaluation_visual_scoring} lists the evaluators. We retain each benchmark's averaging and category-weighting rules: GenEval and T2I-ReasonBench average accuracy over six compositional categories and four reasoning dimensions, respectively, while WISE-Verified uses its released weights for six knowledge categories. GenEval 2 combines soft question scores geometrically within each prompt before averaging across prompts; DPG-Bench accounts for question dependencies and averages scores over images and prompts. LongText-Bench reports corpus-level text recall separately for English and Chinese. For GenEval, DPG-Bench, and LongText-Bench, all four outputs per input are evaluated and combined using the respective scoring rules.

For editing, GEdit-Bench reports VIEScore Overall, macro-averaged over 11 tasks, and ImgEdit macro-averages rubric scores over nine editing types. KRIS-Bench reports Overall as the pooled mean of applicable rubric scores normalized to 0--100. RISE reports the fraction of examples satisfying all required editing criteria. Judgment-based scores aggregate valid judgments according to the benchmark's rules.

\begin{table}[!t]
\centering
\captionsetup{position=top,skip=4pt}
\caption{Evaluators used for image generation and editing.}
\label{tab:evaluation_visual_scoring}
\paperTableStyle
\setlength{\tabcolsep}{4pt}
\scaleTableToWidth{\columnwidth}{%
\begin{tabular}{@{}ll@{}}
\toprule
\textbf{Benchmark} & \textbf{Evaluator} \\
\midrule
GenEval & Mask2Former + CLIP \\
GenEval 2 & Qwen3-VL-8B-Instruct \\
DPG-Bench & mPLUG \\
LongText-Bench & Qwen2.5-VL-7B-Instruct \\
WISE-Verified & Qwen3.5-35B-A3B \\
T2I-ReasonBench & Qwen2.5-VL-72B-Instruct \\
\addlinespace[3pt]
GEdit-Bench & GPT-4.1 \\
ImgEdit & GPT-4o \\
KRIS-Bench & GPT-4o \\
RISE & GPT-4.1 \\
\bottomrule
\end{tabular}%
}
\end{table}

\paragraph{Combining benchmark settings.}
For each model, we average the Standard and Vision accuracies into one MMMU-Pro score. LongText-Bench is evaluated separately in English and Chinese, and the tables retain both text scores in EN / ZH order. For group summaries, their arithmetic mean forms one LongText-Bench score. Each of these benchmarks therefore contributes once to its evaluation group.

\paragraph{Relative gains over BAGEL.}
Let $s_b(m)$ denote method $m$'s score on benchmark $b$ after the within-benchmark aggregation above. For evaluation group $g$, we report the mean relative improvement over BAGEL:
\begin{equation}
\Delta_g(m)=\frac{100}{|g|}\sum_{b\in g}
\left(\frac{s_b(m)}{s_b(\mathrm{BAGEL})}-1\right).
\label{eq:group_relative_change}
\end{equation}
Benchmarks have equal weight within each group. We compute these gains from full-precision scores and report the six group means separately. \Cref{fig:joint_distillation_gap,tab:state_sources_summary,tab:task_composition_summary} use this same definition.

\paragraph{Task-specific comparisons.}
The task-specific reference is U-OPD for both understanding groups and GE-OPD for the four generation and editing groups. The parenthesized differences in \cref{tab:task_composition_summary} subtract this reference's group mean from IRIS-OPD's group mean. They are expressed in percentage points of mean relative improvement over BAGEL and are computed before display rounding.

\section{Complete Quantitative Results}
\label{sec:complete_results}

\Cref{tab:complete_understanding,tab:complete_visual,tab:complete_thinking_visual} report results on all 22 benchmarks for BAGEL and 12 post-trained variants. LongText-Bench retains its English and Chinese scores in one cell. The rows group two joint SFT baselines, four task-specific SFT variants, two task-specific OPD variants, and three distillation controls, followed by IRIS-OPD. Reference-SFT and Teacher-SFT use dataset-provided and teacher-generated targets, respectively. The U- and GE- prefixes restrict these SFT baselines to understanding and generation/editing; without these prefixes, they train jointly. The Data column identifies the post-training tasks: U for understanding, G for generation, and E for editing. A dash denotes BAGEL before post-training.

The main-text ablations in \cref{tab:state_sources,tab:task_composition} report one general and one reasoning benchmark per task in their native score units. The complete tables retain every evaluated entry for these comparisons, including performance outside each specialist's training tasks. \Cref{tab:state_sources_summary,tab:task_composition_summary} additionally summarize all six evaluation groups using the mean relative improvement over BAGEL defined in \cref{eq:group_relative_change}. These summaries aggregate the full evaluation suite. \cref{fig:joint_distillation_gap} visualizes the gains for IRIS-OPD and the corresponding task-specific models.

\Cref{tab:state_sources_summary} shows that IRIS-OPD achieves higher mean relative gains over BAGEL than Student-KD, Teacher-KD, and Reference-KD in all six evaluation groups across the complete benchmark suite.

\begin{table*}[!t]
\centering
\captionsetup{position=top,skip=4pt}
\caption{Complete understanding results. SEED-Bench uses the image subset; MMMU-Pro averages Standard and Vision accuracy with CoT. Other notation follows \cref{sec:complete_results}.}
\label{tab:complete_understanding}
\label{tab:complete_reasoning_u}
\paperTableStyle
\setlength{\arrayrulewidth}{0.45pt}
\fontsize{9}{10.8}\selectfont
\setlength{\tabcolsep}{1pt}
\renewcommand{\benchhead}[1]{#1}
\setlength{\tablegroupwidth}{0pt}%
\measureGroupCell{\benchhead{BLINK}}%
\measureGroupCell{\benchhead{MMMU}}%
\measureGroupCell{\textbf{63.8}}%
\measureGroupCell{\textbf{55.1}}%
\measureGroupCell{\textbf{63.6}}%
\measureGroupCell{\textbf{56.7}}%
\measureGroupCell{\textbf{64.7}}%
\measureGroupCell{\textbf{59.0}}%
\measureGroupCell{\textbf{64.9}}%
\measureGroupCell{\textbf{55.0}}%
\measureGroupCell{\textbf{65.5}}%
\measureGroupCell{\textbf{57.0}}%
\measureGroupCell{\textbf{64.0}}%
\measureGroupCell{\textbf{51.8}}%
\measureGroupCell{\textbf{63.9}}%
\measureGroupCell{\textbf{54.4}}%
\measureGroupCell{\textbf{65.5}}%
\measureGroupCell{\textbf{54.8}}%
\measureGroupCell{\textbf{64.2}}%
\measureGroupCell{\textbf{53.2}}%
\measureGroupCell{\textbf{65.4}}%
\measureGroupCell{\textbf{57.3}}%
\measureGroupCell{\textbf{65.2}}%
\measureGroupCell{\textbf{55.3}}%
\measureGroupCell{\textbf{65.1}}%
\measureGroupCell{\textbf{56.7}}%
\measureGroupCell{\textbf{65.2}}%
\measureGroupCell{\textbf{55.7}}%
\scaleTableToWidth{\textwidth}{%
\begin{tabular}{@{}l@{\hspace{1pt}}|c|ccccccc|ccccc@{}}
\toprule[0.9pt]
 & & \multicolumn{7}{c|}{\textbf{\benchhead{General benchmarks}}} & \multicolumn{5}{c}{\textbf{\benchhead{Reasoning benchmarks}}} \\[2pt]
Method & Data & \benchhead{MMBench} & \benchhead{MMStar} & \benchhead{SEED-Bench} & \benchhead{MM-Vet} & \benchhead{MM-Vet v2} & \benchhead{OCRBench} & \groupcell{\benchhead{BLINK}} & \groupcell{\benchhead{MMMU}} & \benchhead{MMMU-Pro} & \benchhead{MATH-Vision} & \benchhead{MathVerse} & \benchhead{VisuLogic} \\[2pt]
\midrule
BAGEL & \textemdash & 85.1 & 65.4 & 77.1 & 58.9 & 53.5 & 813 & \groupcell{63.8} & \groupcell{55.1} & 37.0 & 24.3 & 48.5 & 30.0 \\
\specialrule{0.35pt}{3pt}{2pt}
\multicolumn{14}{@{}l@{}}{\traininggroup{Joint SFT}} \\[-1pt]
+ Reference-SFT & U, G, E & 85.1 & 66.8 & 77.0 & \textbf{62.1} & 53.9 & 827 & \groupcell{63.6} & \groupcell{56.7} & 35.6 & 23.8 & 50.2 & 27.6 \\
+ Teacher-SFT & U, G, E & 85.0 & 67.5 & \underline{78.0} & 58.5 & 55.4 & \textbf{844} & \groupcell{64.7} & \groupcell{\textbf{59.0}} & \underline{38.4} & 30.2 & \underline{54.5} & \underline{31.0} \\
\specialrule{0.35pt}{3pt}{2pt}
\multicolumn{14}{@{}l@{}}{\traininggroup{Task-specific SFT}} \\[-1pt]
+ U-Reference-SFT & U & 84.8 & 67.7 & 77.1 & 59.6 & 51.7 & 816 & \groupcell{64.9} & \groupcell{55.0} & 35.8 & 23.9 & 47.3 & 30.5 \\
+ U-Teacher-SFT & U & 85.3 & 67.1 & 77.9 & 57.9 & 54.7 & 840 & \groupcell{\textbf{65.5}} & \groupcell{57.0} & 37.5 & 29.3 & 48.9 & 30.5 \\
+ GE-Reference-SFT & G, E & 85.4 & 65.3 & 77.1 & 58.8 & 55.8 & 810 & \groupcell{64.0} & \groupcell{51.8} & 36.2 & 23.9 & 49.1 & 30.7 \\
+ GE-Teacher-SFT & G, E & 85.1 & 65.5 & 77.1 & 58.4 & 54.8 & 809 & \groupcell{63.9} & \groupcell{54.4} & 36.2 & 23.8 & 48.2 & 30.4 \\
\specialrule{0.35pt}{3pt}{2pt}
\multicolumn{14}{@{}l@{}}{\traininggroup{Task-specific OPD}} \\[-1pt]
+ U-OPD & U & \textbf{85.9} & \textbf{68.8} & \textbf{78.1} & 59.1 & \underline{56.0} & 840 & \groupcell{\textbf{65.5}} & \groupcell{54.8} & 37.6 & 28.7 & 51.6 & \textbf{31.6} \\
+ GE-OPD & G, E & 85.2 & 65.3 & 77.0 & 58.9 & 52.9 & 816 & \groupcell{64.2} & \groupcell{53.2} & 37.4 & 24.3 & 48.0 & 30.1 \\
\specialrule{0.35pt}{3pt}{2pt}
\multicolumn{14}{@{}l@{}}{\traininggroup{Distillation controls}} \\[-1pt]
+ Student-KD & U, G, E & \underline{85.6} & \underline{67.9} & 77.8 & 59.3 & 54.3 & 837 & \groupcell{\underline{65.4}} & \groupcell{\underline{57.3}} & 37.6 & \underline{30.3} & \textbf{55.3} & 30.0 \\
+ Teacher-KD & U, G, E & 84.9 & 66.2 & 77.8 & \underline{60.5} & \textbf{56.2} & 838 & \groupcell{65.2} & \groupcell{55.3} & \underline{38.4} & 29.9 & 52.5 & 30.4 \\
+ Reference-KD & U, G, E & 85.1 & 67.3 & 77.8 & 58.5 & 55.7 & 838 & \groupcell{65.1} & \groupcell{56.7} & 37.7 & 28.7 & 54.2 & 30.9 \\
\specialrule{0.75pt}{3pt}{2pt}
\jointrowband
\rowcolor{jointrow}[0pt][0pt]
\textbf{+ IRIS-OPD} & U, G, E & 85.2 & 67.7 & \underline{78.0} & 59.9 & 55.4 & \underline{843} & \groupcell{65.2} & \groupcell{55.7} & \textbf{39.1} & \textbf{31.3} & 54.3 & \underline{31.0} \\
\bottomrule[0.9pt]
\end{tabular}%
}
\end{table*}

\begin{table*}[!t]
\centering
\captionsetup{position=top,skip=4pt}
\caption{Complete generation and editing results. LongText-Bench reports EN / ZH scores; GEdit-Bench uses its English subset. Other notation follows \cref{sec:complete_results}.}
\label{tab:complete_visual}
\label{tab:complete_generation}
\label{tab:complete_editing}
\paperTableStyle
\setlength{\arrayrulewidth}{0.45pt}
\fontsize{9}{10.8}\selectfont
\setlength{\tabcolsep}{2pt}
\renewcommand{\benchhead}[1]{#1}
\scaleTableToWidth{\textwidth}{%
\begin{tabular}{@{}l@{\hspace{1pt}}|c|cccc|cc@{}}
\toprule[0.9pt]
 & & \multicolumn{4}{c|}{\textbf{\benchhead{Generation}}} & \multicolumn{2}{c}{\textbf{\benchhead{Editing}}} \\[2pt]
Method & Data & \benchhead{GenEval} & \benchhead{GenEval 2} & \benchhead{DPG-Bench} & \benchhead{LongText-Bench} & \benchhead{GEdit-Bench} & \benchhead{ImgEdit} \\[2pt]
\midrule
BAGEL & \textemdash & \textbf{0.86} & 22.6 & 85.0 & 0.37 / 0.31 & 7.06 & 3.45 \\
\specialrule{0.35pt}{3pt}{2pt}
\multicolumn{8}{@{}l@{}}{\traininggroup{Joint SFT}} \\[-1pt]
+ Reference-SFT & U, G, E & 0.76 & 4.56 & 76.0 & 0.19 / 0.18 & 6.92 & 3.32 \\
+ Teacher-SFT & U, G, E & \textbf{0.86} & 25.0 & 86.4 & \underline{0.40} / 0.34 & 6.95 & 3.43 \\
\specialrule{0.35pt}{3pt}{2pt}
\multicolumn{8}{@{}l@{}}{\traininggroup{Task-specific SFT}} \\[-1pt]
+ U-Reference-SFT & U & \textbf{0.86} & 23.2 & 85.3 & 0.36 / 0.31 & 7.05 & 3.44 \\
+ U-Teacher-SFT & U & \textbf{0.86} & 22.7 & 85.1 & 0.37 / 0.31 & 7.02 & 3.42 \\
+ GE-Reference-SFT & G, E & 0.74 & 3.18 & 70.7 & 0.05 / 0.08 & 6.85 & 3.28 \\
+ GE-Teacher-SFT & G, E & \underline{0.85} & 26.6 & 87.1 & 0.39 / 0.33 & 6.89 & 3.43 \\
\specialrule{0.35pt}{3pt}{2pt}
\multicolumn{8}{@{}l@{}}{\traininggroup{Task-specific OPD}} \\[-1pt]
+ U-OPD & U & \textbf{0.86} & 22.3 & 85.3 & 0.36 / 0.31 & 7.06 & 3.46 \\
+ GE-OPD & G, E & \textbf{0.86} & \textbf{29.9} & \textbf{87.5} & \textbf{0.42} / \underline{0.35} & \textbf{7.18} & \textbf{3.69} \\
\specialrule{0.35pt}{3pt}{2pt}
\multicolumn{8}{@{}l@{}}{\traininggroup{Distillation controls}} \\[-1pt]
+ Student-KD & U, G, E & \textbf{0.86} & 27.7 & 87.1 & \textbf{0.42} / \underline{0.35} & 6.82 & \underline{3.68} \\
+ Teacher-KD & U, G, E & \underline{0.85} & 24.5 & 86.2 & 0.38 / \textbf{0.36} & 6.62 & 3.44 \\
+ Reference-KD & U, G, E & \underline{0.85} & 28.4 & 87.1 & \underline{0.40} / 0.32 & 7.00 & 3.58 \\
\specialrule{0.75pt}{3pt}{2pt}
\jointrowband
\rowcolor{jointrow}[0pt][0pt]
\textbf{+ IRIS-OPD} & U, G, E & \textbf{0.86} & \underline{28.7} & \underline{87.4} & \textbf{0.42} / \textbf{0.36} & \underline{7.13} & \underline{3.68} \\
\bottomrule[0.9pt]
\end{tabular}%
}
\end{table*}

\begin{table*}[!t]
\centering
\begin{minipage}[t]{0.66\textwidth}
\vspace{0pt}
\centering
\captionsetup{position=top,skip=4pt}
\caption{Complete generation and editing results with thinking enabled on all four benchmarks. Other notation follows \cref{sec:complete_results}.}
\label{tab:complete_thinking_visual}
\label{tab:complete_reasoning_g}
\label{tab:complete_reasoning_e}
\paperTableStyle
\setlength{\arrayrulewidth}{0.45pt}
\fontsize{9}{10.8}\selectfont
\setlength{\tabcolsep}{2pt}
\renewcommand{\benchhead}[1]{{\fontsize{8}{9.6}\selectfont #1}}
\scaleTableToWidth{\columnwidth}{%
\begin{tabular}{@{}l@{\hspace{1pt}}|c|cc|cc@{}}
\toprule[0.9pt]
 & & \multicolumn{2}{c|}{\textbf{\benchhead{Generation}}} & \multicolumn{2}{c}{\textbf{\benchhead{Editing}}} \\[2pt]
Method & Data & \benchhead{WISE-Verified} & \benchhead{T2I-ReasonBench} & \benchhead{KRIS-Bench} & \benchhead{RISEBench} \\[2pt]
\midrule
BAGEL & \textemdash & \underline{0.65} & 51.0 & 65.3 & \underline{16.1} \\
\specialrule{0.35pt}{3pt}{2pt}
\multicolumn{6}{@{}l@{}}{\traininggroup{Joint SFT}} \\[-1pt]
+ Reference-SFT & U, G, E & 0.59 & 47.3 & 62.1 & 15.0 \\
+ Teacher-SFT & U, G, E & \textbf{0.66} & 53.0 & 66.0 & 11.7 \\
\specialrule{0.35pt}{3pt}{2pt}
\multicolumn{6}{@{}l@{}}{\traininggroup{Task-specific SFT}} \\[-1pt]
+ U-Reference-SFT & U & 0.64 & 49.9 & 64.8 & \underline{16.1} \\
+ U-Teacher-SFT & U & 0.64 & 49.8 & 64.9 & 15.3 \\
+ GE-Reference-SFT & G, E & 0.61 & 48.6 & 62.5 & 13.3 \\
+ GE-Teacher-SFT & G, E & \underline{0.65} & \textbf{53.6} & 65.6 & 14.4 \\
\specialrule{0.35pt}{3pt}{2pt}
\multicolumn{6}{@{}l@{}}{\traininggroup{Task-specific OPD}} \\[-1pt]
+ U-OPD & U & 0.63 & 51.1 & 64.6 & 11.4 \\
+ GE-OPD & G, E & \underline{0.65} & 53.1 & \textbf{68.6} & \underline{16.1} \\
\specialrule{0.35pt}{3pt}{2pt}
\multicolumn{6}{@{}l@{}}{\traininggroup{Distillation controls}} \\[-1pt]
+ Student-KD & U, G, E & \underline{0.65} & \underline{53.2} & \underline{68.3} & 14.4 \\
+ Teacher-KD & U, G, E & 0.64 & 50.3 & 67.0 & 10.3 \\
+ Reference-KD & U, G, E & \underline{0.65} & 51.6 & 67.3 & 15.8 \\
\specialrule{0.75pt}{3pt}{2pt}
\jointrowband
\rowcolor{jointrow}[0pt][0pt]
\textbf{+ IRIS-OPD} & U, G, E & \textbf{0.66} & \underline{53.2} & \underline{68.3} & \textbf{17.2} \\
\bottomrule[0.9pt]
\end{tabular}%
}
\end{minipage}
\par\vspace{12pt}
\begingroup
\captionsetup{position=top,skip=6pt}
\caption{Full-suite group means for the distillation-state source ablation. Each entry is the mean relative gain over BAGEL (\%; \cref{eq:group_relative_change}) across all benchmarks in its group. Bold marks the best mean per column.}
\label{tab:state_sources_summary}
\paperTableStyle
\fontsize{10}{12}\selectfont
\renewcommand{\arraystretch}{1.2}
\setlength{\tabcolsep}{4pt}
\setlength{\arrayrulewidth}{0.45pt}
\setlength{\tablegroupwidth}{\dimexpr(0.81\textwidth-12\tabcolsep-3\arrayrulewidth)/6\relax}
\scaleTableToWidth{\textwidth}{%
\begin{tabular}{@{}>{\raggedright\arraybackslash}p{0.19\textwidth}|cc|cc|cc@{}}
\toprule[0.9pt]
 & \multicolumn{2}{c|}{\textbf{Understanding}} & \multicolumn{2}{c|}{\textbf{Generation}} & \multicolumn{2}{c}{\textbf{Editing}} \\[2pt]
\textbf{Method} & \groupcell{General} & \groupcell{Reasoning} & \groupcell{General} & \groupcell{Reasoning} & \groupcell{General} & \groupcell{Reasoning} \\[2pt]
\midrule
+ Student-KD & \groupcell{+1.85} & \groupcell{+8.88} & \groupcell{+9.23} & \groupcell{+2.83} & \groupcell{+1.66} & \groupcell{-2.87} \\
+ Teacher-KD & \groupcell{+2.13} & \groupcell{+7.36} & \groupcell{+4.04} & \groupcell{-1.00} & \groupcell{-3.23} & \groupcell{-16.9} \\
+ Reference-KD & \groupcell{+1.72} & \groupcell{+7.50} & \groupcell{+7.86} & \groupcell{+0.75} & \groupcell{+1.44} & \groupcell{+0.65} \\
\specialrule{0.65pt}{3pt}{2pt}
\jointrowband
\rowcolor{jointrow}[0pt][0pt]
\textbf{+ IRIS-OPD} & \groupcell{\textbf{+2.28}} & \groupcell{\textbf{+10.2}} & \groupcell{\textbf{+11.0}} & \groupcell{\textbf{+3.24}} & \groupcell{\textbf{+3.90}} & \groupcell{\textbf{+5.71}} \\
\bottomrule[0.9pt]
\end{tabular}%
}
\par\endgroup

\vspace{12pt}

\begingroup
\captionsetup{position=top,skip=6pt}
\caption{Full-suite group means for joint and task-specific distillation. Values are mean relative gains over BAGEL (\%). For IRIS-OPD, parentheses give the difference from U-OPD in understanding and GE-OPD in generation/editing, in percentage points. Bold marks the best mean per column.}
\label{tab:task_composition_summary}
\paperTableStyle
\fontsize{10}{12}\selectfont
\renewcommand{\arraystretch}{1.2}
\setlength{\tabcolsep}{4pt}
\setlength{\arrayrulewidth}{0.45pt}
\setlength{\tablegroupwidth}{\dimexpr(0.81\textwidth-12\tabcolsep-3\arrayrulewidth)/6\relax}
\scaleTableToWidth{\textwidth}{%
\begin{tabular}{@{}>{\raggedright\arraybackslash}p{0.19\textwidth}|cc|cc|cc@{}}
\toprule[0.9pt]
 & \multicolumn{2}{c|}{\textbf{Understanding}} & \multicolumn{2}{c|}{\textbf{Generation}} & \multicolumn{2}{c}{\textbf{Editing}} \\[2pt]
\textbf{Method} & \groupcell{General} & \groupcell{Reasoning} & \groupcell{General} & \groupcell{Reasoning} & \groupcell{General} & \groupcell{Reasoning} \\[2pt]
\midrule
+ U-OPD & \groupcell{\textbf{+2.63}} & \groupcell{+6.21} & \groupcell{-0.82} & \groupcell{-1.33} & \groupcell{+0.08} & \groupcell{-15.2} \\
+ GE-OPD & \groupcell{-0.05} & \groupcell{-0.57} & \groupcell{\textbf{+11.9}} & \groupcell{+2.38} & \groupcell{\textbf{+4.32}} & \groupcell{+2.55} \\
\specialrule{0.65pt}{3pt}{2pt}
\jointrowband
\rowcolor{jointrow}[0pt][0pt]
\textbf{+ IRIS-OPD} & \groupcell{+2.28 (-0.35)} & \groupcell{\textbf{+10.2} (+3.94)} & \groupcell{+11.0 (-0.86)} & \groupcell{\textbf{+3.24} (+0.86)} & \groupcell{+3.90 (-0.43)} & \groupcell{\textbf{+5.71} (+3.16)} \\
\bottomrule[0.9pt]
\end{tabular}%
}
\par\endgroup

\end{table*}

\end{document}